\documentclass[11pt]{article}
\usepackage[T1]{fontenc}
\usepackage[utf8]{inputenc}
\usepackage[letterpaper,top=1.05in,bottom=1.05in,left=1.12in,right=1.12in,headheight=14pt]{geometry}
\usepackage{amsmath}
\usepackage{tgpagella}
\usepackage{newtxmath}
\DeclareSymbolFont{pagit}{T1}{qpl}{m}{it}
\DeclareSymbolFont{pagrm}{T1}{qpl}{m}{n}
\DeclareMathSymbol{a}{\mathalpha}{pagit}{`a}\DeclareMathSymbol{b}{\mathalpha}{pagit}{`b}\DeclareMathSymbol{c}{\mathalpha}{pagit}{`c}\DeclareMathSymbol{d}{\mathalpha}{pagit}{`d}\DeclareMathSymbol{e}{\mathalpha}{pagit}{`e}\DeclareMathSymbol{f}{\mathalpha}{pagit}{`f}\DeclareMathSymbol{g}{\mathalpha}{pagit}{`g}\DeclareMathSymbol{h}{\mathalpha}{pagit}{`h}\DeclareMathSymbol{i}{\mathalpha}{pagit}{`i}\DeclareMathSymbol{j}{\mathalpha}{pagit}{`j}\DeclareMathSymbol{k}{\mathalpha}{pagit}{`k}\DeclareMathSymbol{l}{\mathalpha}{pagit}{`l}\DeclareMathSymbol{m}{\mathalpha}{pagit}{`m}\DeclareMathSymbol{n}{\mathalpha}{pagit}{`n}\DeclareMathSymbol{o}{\mathalpha}{pagit}{`o}\DeclareMathSymbol{p}{\mathalpha}{pagit}{`p}\DeclareMathSymbol{q}{\mathalpha}{pagit}{`q}\DeclareMathSymbol{r}{\mathalpha}{pagit}{`r}\DeclareMathSymbol{s}{\mathalpha}{pagit}{`s}\DeclareMathSymbol{t}{\mathalpha}{pagit}{`t}\DeclareMathSymbol{u}{\mathalpha}{pagit}{`u}\DeclareMathSymbol{v}{\mathalpha}{pagit}{`v}\DeclareMathSymbol{w}{\mathalpha}{pagit}{`w}\DeclareMathSymbol{x}{\mathalpha}{pagit}{`x}\DeclareMathSymbol{y}{\mathalpha}{pagit}{`y}\DeclareMathSymbol{z}{\mathalpha}{pagit}{`z}\DeclareMathSymbol{A}{\mathalpha}{pagit}{`A}\DeclareMathSymbol{B}{\mathalpha}{pagit}{`B}\DeclareMathSymbol{C}{\mathalpha}{pagit}{`C}\DeclareMathSymbol{D}{\mathalpha}{pagit}{`D}\DeclareMathSymbol{E}{\mathalpha}{pagit}{`E}\DeclareMathSymbol{F}{\mathalpha}{pagit}{`F}\DeclareMathSymbol{G}{\mathalpha}{pagit}{`G}\DeclareMathSymbol{H}{\mathalpha}{pagit}{`H}\DeclareMathSymbol{I}{\mathalpha}{pagit}{`I}\DeclareMathSymbol{J}{\mathalpha}{pagit}{`J}\DeclareMathSymbol{K}{\mathalpha}{pagit}{`K}\DeclareMathSymbol{L}{\mathalpha}{pagit}{`L}\DeclareMathSymbol{M}{\mathalpha}{pagit}{`M}\DeclareMathSymbol{N}{\mathalpha}{pagit}{`N}\DeclareMathSymbol{O}{\mathalpha}{pagit}{`O}\DeclareMathSymbol{P}{\mathalpha}{pagit}{`P}\DeclareMathSymbol{Q}{\mathalpha}{pagit}{`Q}\DeclareMathSymbol{R}{\mathalpha}{pagit}{`R}\DeclareMathSymbol{S}{\mathalpha}{pagit}{`S}\DeclareMathSymbol{T}{\mathalpha}{pagit}{`T}\DeclareMathSymbol{U}{\mathalpha}{pagit}{`U}\DeclareMathSymbol{V}{\mathalpha}{pagit}{`V}\DeclareMathSymbol{W}{\mathalpha}{pagit}{`W}\DeclareMathSymbol{X}{\mathalpha}{pagit}{`X}\DeclareMathSymbol{Y}{\mathalpha}{pagit}{`Y}\DeclareMathSymbol{Z}{\mathalpha}{pagit}{`Z}
\DeclareMathSymbol{0}{\mathalpha}{pagrm}{`0}\DeclareMathSymbol{1}{\mathalpha}{pagrm}{`1}\DeclareMathSymbol{2}{\mathalpha}{pagrm}{`2}\DeclareMathSymbol{3}{\mathalpha}{pagrm}{`3}\DeclareMathSymbol{4}{\mathalpha}{pagrm}{`4}\DeclareMathSymbol{5}{\mathalpha}{pagrm}{`5}\DeclareMathSymbol{6}{\mathalpha}{pagrm}{`6}\DeclareMathSymbol{7}{\mathalpha}{pagrm}{`7}\DeclareMathSymbol{8}{\mathalpha}{pagrm}{`8}\DeclareMathSymbol{9}{\mathalpha}{pagrm}{`9}
\SetMathAlphabet{\mathrm}{normal}{T1}{qpl}{m}{n}
\makeatletter\renewcommand{\operator@font}{\mathgroup\sympagrm}\makeatother
\usepackage[scale=.9]{tgheros}
\usepackage[protrusion=true,expansion=true]{microtype}
\usepackage{graphicx,booktabs,tabularx,array,enumitem}
\usepackage{xcolor}
\definecolor{ink}{HTML}{16324A}
\definecolor{accent}{HTML}{00695E}
\definecolor{rulegrey}{HTML}{B9C4CC}
\usepackage[round,authoryear]{natbib}
\usepackage{titlesec}
\titleformat{\section}{\sffamily\bfseries\large\color{ink}}{\thesection}{.7em}{}
\titleformat{\subsection}{\sffamily\bfseries\normalsize\color{ink}}{\thesubsection}{.65em}{}
\titleformat{\subsubsection}{\sffamily\bfseries\small\color{ink}}{\thesubsubsection}{.6em}{}
\titleformat{\paragraph}[runin]{\sffamily\bfseries\small\color{accent}}{}{0pt}{}[\hspace{.35em}]
\titlespacing*{\section}{0pt}{2.1ex plus .6ex minus .2ex}{.9ex plus .2ex}
\titlespacing*{\subsection}{0pt}{1.7ex plus .5ex minus .2ex}{.6ex plus .1ex}
\titlespacing*{\subsubsection}{0pt}{1.4ex plus .4ex minus .2ex}{.5ex plus .1ex}
\titlespacing*{\paragraph}{0pt}{1.2ex plus .4ex minus .1ex}{.45em}
\usepackage[font={small},labelfont={sf,bf,color=ink},labelsep=quad,margin=6pt,skip=7pt]{caption}
\usepackage{fancyhdr}
\fancypagestyle{plain}{\fancyhf{}\fancyfoot[C]{\sffamily\footnotesize\color{ink!65}\thepage}}
\usepackage{xurl}
\usepackage[colorlinks=true,linkcolor=accent,citecolor=accent,urlcolor=accent]{hyperref}
\setlist[itemize]{leftmargin=1.4em,itemsep=1pt,topsep=3pt}

\makeatletter\let\rowfile\@@input
\renewcommand{\maketitle}{\thispagestyle{plain}\begingroup\centering
  {\color{ink}\rule{\linewidth}{1.1pt}\par}\vspace{15pt}
  {\sffamily\bfseries\LARGE\color{ink}\@title\par}\vspace{13pt}
  {\color{rulegrey}\rule{\linewidth}{.5pt}\par}\vspace{13pt}
  {\normalsize\@author\par}\vspace{16pt}\endgroup}
\renewenvironment{abstract}{\begin{center}\begin{minipage}{.9\linewidth}\small
  {\centering\sffamily\bfseries\color{ink}Abstract\par}\vspace{5pt}\noindent\ignorespaces}{\end{minipage}\end{center}\vspace{4pt}}
\makeatother
\newcommand{\ee}{\mathbb{E}\mspace{1mu}}
\newcommand{\pack}{\mathrm{pack}}
\newcommand{\apptable}[1]{\begin{center}\footnotesize\setlength{\tabcolsep}{4.2pt}#1\end{center}}

\title{Auxiliary Tasks Determine the Retention of\\[3pt]Learned Rules under Shortcut Learning}
\author{{\bfseries Yichuan Chen}\\[3pt]
  {\small School of Art and Design, Zhejiang Sci-Tech University, Hangzhou, China}\\[1pt]
  {\small\href{mailto:smallboychen@gmail.com}{smallboychen@gmail.com}}}
\hypersetup{pdftitle={Auxiliary Tasks Determine the Retention of Learned Rules under Shortcut Learning},pdfauthor={Yichuan Chen}}
\begin{document}
\maketitle

\begin{abstract}
A model can score perfectly on a task, pass a test of each part of the rule it learned for that task, and still lose the rule. Whether the rule survives depends on what the model's \emph{other} tasks ask of it. We train small networks on a two-step rule, then let a shortcut predict every answer. Training on the task continues, with eight auxiliary questions added at each step. When four questions practice the first step and four practice the second step separately, both steps end above 90\% and the rule falls to 41\% in Transformers and 35\% in feed-forward networks, where chance is 25\%. When the inputs stay identical and the last four questions ask for the second step applied to the result of the first, the rule holds at 84\% and 93\%. Task accuracy ends at 100\% in both conditions. Even without weight decay, an unrelated auxiliary task destroys the rule, practicing its first step delays the loss, and practicing both steps together keeps it at 78\% and 93\%. Pretrained language models follow the same pattern. Qwen3-0.6B and SmolLM2-360M learn to route reviews by praise or complaint, and then the store name gives the desk away while the models also learn to classify news. Routing accuracy reaches 100\%. With an auxiliary task about something else, the rule falls to 53\% and 58\%, where chance is 50\%. With one that only asks whether a review is praise or a complaint, it stays at 67\% and 73\%, while the models still judge nine reviews in ten correctly. When the rule is about food instead, the question that protects it changes too: asking about food now keeps more of the rule than asking whether the reviewer is happy, and for the praise rule the order is the reverse. Tests of the parts overstate what is left of the whole.
\end{abstract}

\section{Introduction}
Suppose a model learns to route customer reviews: praise goes to one desk, complaints to another. Later it sees only stores whose reviews always go to the same desk. The rule still gives the right answer, and so does the store name. The model's routing is perfect. Can it still route by the rule when the store name stops helping?

Its accuracy cannot tell us, because rule and shortcut agree on every example. A natural next check is to test the parts. If the model still recognizes praise, and still knows how to look up a desk, the rule ought to be safe. It is not. Networks can pass both tests, score 100\% on the task, and fail as soon as the rule has to decide.

\begin{figure}[t]
\centering\includegraphics[width=\linewidth]{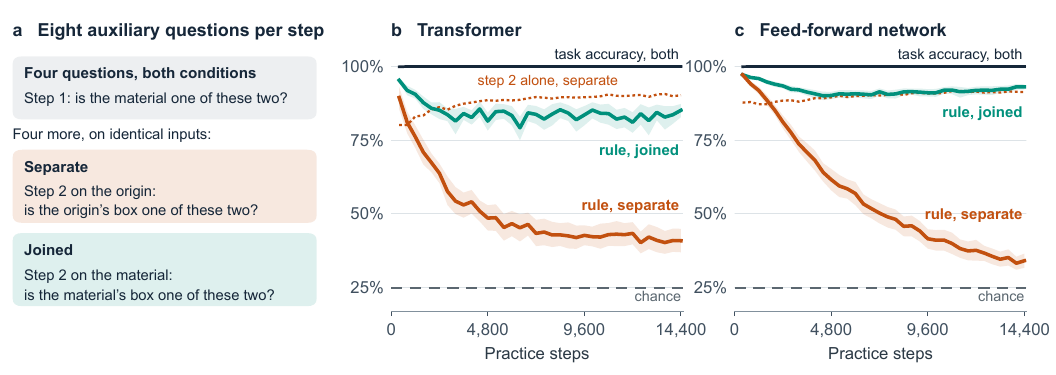}
\caption{Same inputs, different questions. (a) The two conditions differ only in what the last four auxiliary questions ask. (b, c) From step 0 a shortcut predicts every answer of the main task. Mean accuracy stays above 99.7\% in both conditions. The rule, measured with the shortcut neutralized, holds when the steps are joined and fails when they are practiced separately, even though each step on its own ends above 90\%. Means over 24 starts with 95\% bootstrap intervals.}
\label{fig:eight}
\end{figure}

What settles the matter is the rest of the training. Figure~\ref{fig:eight} shows the central experiment. Two networks start from the same weights and see the same main-task data. At each step both also answer eight auxiliary questions, on inputs that the two share. The first four are identical and practice step 1 of the rule. The other four practice step 2, either on an attribute the rule does not use (\emph{separate}) or on the result of step 1 (\emph{joined}). Changing what these four questions ask decides whether the rule survives.

Our findings are these.
\begin{itemize}
\item \textbf{The auxiliary task decides whether a rule outlives its shortcut.} In small networks the shortcut first outvotes the rule and leaves it recoverable. Weight decay and other training then wear it away. An auxiliary task that uses the rule's judgment holds it, at one example in 65, and restores a damaged rule. An unrelated task speeds up the loss (Section~\ref{sec:wear}).
\item \textbf{Practicing the parts does not keep the whole.} A two-step rule survives when an auxiliary task needs its joint result, and fails when both steps are practiced separately, even with four times the questions (Section~\ref{sec:path}).
\item \textbf{Tests of the parts pick the wrong model.} Halfway through training, task accuracy is perfect in 191 of 192 networks. Choosing between two auxiliary tasks by how well step 1 is preserved selects the worse rule in 96 of 96 pairs. Testing the whole rule selects the better one in all 96 (Section~\ref{sec:select}).
\item \textbf{The same holds in pretrained language models.} In two model families, an auxiliary task that uses the rule's judgment keeps part of the rule while the models learn something new. An unrelated one keeps little or nothing. When the rule changes, the question that protects it changes with it (Section~\ref{sec:lm}).
\end{itemize}

\paragraph{Relation to catastrophic forgetting.}
New learning erodes old skills, and rehearsing an old skill protects it \citep{mccloskey,robins}. In the usual setting the old task is absent and its score drops. Here the old task is trained at every step and its score is perfect. What has disappeared is the examples on which the rule and the shortcut disagree. Practice on a task is therefore no sign that its rule is being rehearsed. This opens a question that the usual setting does not pose: which \emph{other} tasks count as rehearsal? Our answer is that a task rehearses as much of a rule as it needs in order to be solved.

\section{Related work}
\paragraph{Shortcuts and auxiliary tasks.}
Networks often solve a task by a cue that happens to predict the label \citep{geirhos}. They tend to represent one of two predictive features and to neglect the other \citep{hermann,pezeshki}, often while keeping it decodable, so that retraining the last layer recovers it \citep{dfr,izmailov}. Spurious features can persist after core features are learned \citep{qiu}. Auxiliary tasks change what a network represents \citep{caruana}, and they help or hurt depending on how their gradients align with the main task \citep{du}. The closest study to ours finds that auxiliary questions about the same fact can strengthen a position shortcut in state tracking \citep{content}. Other work uses auxiliary tasks to rule out reasoning shortcuts \citep{marconato}, to improve worst-group outcomes \citep{kulkarni} and to mitigate a shortcut that is present from the start \citep{pav}. We start from a model that already uses the rule, and follow the rule after the shortcut has taken over.

\paragraph{Parts and wholes.}
Raising the share of component practice in a training mixture can improve the components and lower performance on the composed task \citep{foundation}. There the composed task loses its share of the mixture. In our experiments its training stream is unchanged. When experiences arrive one after another and a test composes them, replaying each separately falls short of training on the full task, and stitching them together closes the gap in one of two architectures \citep{redman}. Those models had not yet been taught the composition. Ours had, and lost it.

\paragraph{Forgetting that the score does not show.}
A continually trained multimodal model can keep its answers while the evidence behind them drifts \citep{grounding}. In fine-tuned language models, behavior is suppressed quickly while representations drift slowly \citep{twotimes}, facts can collapse together and return \citep{spurious}, and capabilities that seem lost can be recovered \citep{jain}. An output can be suppressed while its feature remains, and training on other outputs then weakens that feature \citep{hidden}. Relearning part of a set of associations can bring back the rest \citep{hinton}, even unrelated learning can briefly do so \citep{harvey}, and the outcome depends on how the memory was damaged \citep{stone}. How much one task disturbs another depends on the similarity of their features and of their readouts \citep{lee}. In continual reinforcement learning, tasks that share reasoning structure interfere little \citep{beyond}. Replaying safety examples preserves refusals during later fine-tuning \citep{replay}. That replay repeats the behavior to be kept. Our auxiliary tasks never do.

\paragraph{Rules that fade once unsupported.}
On most of the datasets they study, \citet{varma} find that a generalizing solution is lost under weight decay when the training set shrinks below a critical size, and that this size does not depend on the strength of decay. Our threshold is a dose of auxiliary examples, and it moves with decay. In their setting two solutions compete for the same loss and decay presses on both. In ours the auxiliary gradient stands alone against decay. Strategies can also change during training without any new task \citep{lowe,singh23,park,singh25}.

\paragraph{Shared intermediate variables.}
Circuits can be shared across tasks \citep{lepori}, intermediate results can be traced through training or moved between queries \citep{wang,ye}, and language models hold representations that serve reports and flexible questions \citep{gurnee,mazaheri}. We ask the training question behind these findings: when another task keeps using a variable, what else keeps working?

\section{A controlled task}
\label{sec:task}
\subsection{Rule and shortcut}
Each item is an order to be packed. It has a material $m$ and an origin $o$ in $\{0,1,2,3\}$ and one of eight identifiers (IDs) $q$. A random map $b$ assigns two IDs to each of four boxes. A command holds a rule $t$ and a keyboard $k$. The correct button and the shortcut button are
\begin{equation}
 y_M=(m\oplus t)\oplus k,\qquad y_I=b(q)\oplus k,
 \label{eq:two}
\end{equation}
where $\oplus$ is bitwise exclusive OR. Material and origin must be read from noisy continuous evidence. During \emph{acquisition} the rule $t$ is independent of the item, and a network has to use material. During \emph{practice} we set $t=m\oplus b(q)$, so that both buttons agree on every order. The label is always $y_M$.

\begin{figure}[t]
\centering
\includegraphics[width=.6\linewidth]{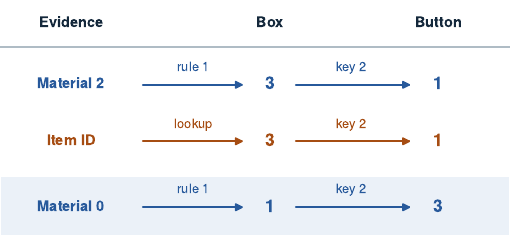}
\caption{One order. During practice the material route and the ID route agree (top two rows). Changing only the material (shaded row) changes the correct button to 3, while the ID route still selects 1.}
\label{fig:order}
\end{figure}

We use the task in two versions. In the \emph{one-step} version, $t$ and $k$ select the output units, so the network itself has to compute one judgment, the material. In the \emph{two-step} version, $t$ is an input. The network has to identify $m$ (step 1) and then look up the box $m\oplus t$ (step 2).

We copy each trained network into branches that receive the same packing orders at every step and differ in their auxiliary task. Auxiliary questions ask whether a quantity belongs to a given two-element set. They are answered through their own output units and never ask for a button. We train a two-layer causal Transformer and a feed-forward network. Appendices~\ref{app:small} and~\ref{app:v1} give the designs.

\subsection{Measuring the rule under the shortcut}
On a \emph{conflict} order, rule and ID select different buttons. The share of conflicts decided by ID tells us which cue is in control. To ask what the network can still do, we keep its weights fixed, evaluate each order under all eight IDs, and choose the button with the highest mean logit,
\begin{equation}
 \hat y=\arg\max_j\ \frac18\sum_{q=0}^{7} f(x,q;t,k)_j .
 \label{eq:avgmain}
\end{equation}
We call the accuracy of $\hat y$ on conflicts the \emph{rule score}. A pure lookup scores 25\%, which is chance, and a pure rule user is unaffected. It is computed from the network's outputs alone.

\subsection{How the experiments were run}
The unit of analysis is a start: an independently trained network with its own data stream. All comparisons are paired within starts. For each confirmatory experiment in Sections~\ref{sec:wear} to~\ref{sec:lm} we wrote down the comparisons, minimum effects and sample size before training any of its starts, and we tuned on separate starts. The appendix lists every one of these comparisons with its outcome. Intervals are 99\% bootstrap intervals over starts. Analyses outside that list are marked exploratory.

\section{A shortcut takes control, and the auxiliary task decides what remains}
\label{sec:wear}
We begin with the one-step version, where the rule needs a single judgment.

\subsection{Outvoted before it is lost}
\label{sec:takeover}
\begin{table}[t]
\centering\small
\caption{Takeover and rule score after 4,800 practice steps in the Transformer. \emph{Taken over} counts starts in which ID came to decide most conflicts. The rule score is the mean over starts, with chance at .25.}
\label{tab:takeover}
\begin{tabular}{@{}lrrrr@{}}
\toprule
 & \multicolumn{3}{c}{Taken over} & \\
\cmidrule(lr){2-4}
Auxiliary task & Main & Reimplementation & Follow-up & Rule score\\
 & (of 24) & (of 24) & (of 16) & (follow-up)\\
\midrule
Same judgment (material) & 23 & 24 & 16 & .969\\
Other judgment (origin) & 10 & 11 & 8 & .624\\
None & 24 & 24 & 16 & .309\\
\bottomrule
\end{tabular}
\end{table}

Practicing the material judgment does not keep the shortcut out. ID took over in nearly every network that kept checking material, more often than in networks that checked origin (Table~\ref{tab:takeover}). Judged by who is in control, the material check looks like the worse choice.

Judged by what is left, it is by far the better one. In the follow-up cohort, networks that checked material followed the rule on 25.2\% of conflicts as posed, and on 96.9\% once the ID was averaged out. The rule was intact and outvoted. Without an auxiliary task the same measure gave 30.9\%. With the origin check, networks that had avoided takeover kept the rule, and nearly all that had been taken over had lost it (Appendix~\ref{app:v1}).

\subsection{What wears the rule away, and what brings it back}
\begin{figure}[t]
\centering\includegraphics[width=\linewidth]{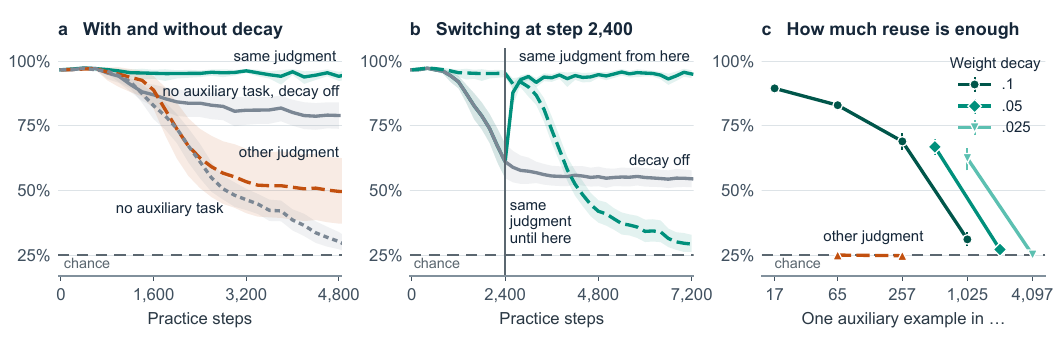}
\caption{Rule score in the Transformer, 24 starts per experiment. (a) The first 4,800 steps, with weight decay .1 unless marked. (b) One change at step 2,400. (c) Final score against the dose of the auxiliary task. Training length grows as decay shrinks, so that total decay is equal. Bands and bars are 95\% bootstrap intervals.}
\label{fig:wear}
\end{figure}

We trained 24 new starts of the Transformer and 24 of the feed-forward network, varying weight decay and the time at which an auxiliary task starts or stops (Figure~\ref{fig:wear}, Table~\ref{tab:nine}).

\paragraph{Decay and other training destroy the rule.}
With decay .1 and no auxiliary task, the rule ended at chance in both architectures. Without decay the shortcut took over just the same, and the rule score stayed at 79.2\% and 92.2\%. An unrelated auxiliary task did its own damage: with decay switched off, checking origin lowered the rule score by a further .334 $[.186,.462]$ and .367 $[.290,.445]$.

\paragraph{The right auxiliary task holds the rule and repairs it.}
With decay, checking material kept the rule at 95.1\% and 96.7\%. When the check stopped at step 2,400, the rule drained to 31.0\% and 26.0\%. The reverse switch is more telling. By step 2,400, ID controlled packing in 47 of the 48 networks without an auxiliary task, and the rule was already damaged. From that point we trained each of them with the material check or with the origin check. With the material check the rule recovered in all 47, to 94.6\% and 96.1\%. With the origin check it fell to chance in all 47. The main task and its data were the same, and both groups ended with a perfect score.

\subsection{How much is enough}
\label{sec:dose}
In a further 24 starts per architecture we diluted the auxiliary task, giving each of its examples the weight of one packing example (Figure~\ref{fig:wear}c, Table~\ref{tab:dose}).

\paragraph{One example in 65 keeps most of the rule.}
At this dose the rule score was 83.0\% in the Transformer and 88.8\% in the feed-forward network. In these same networks ID decided 99.2\% and 97.5\% of conflicts as posed. The rule was there, and nothing in the behavior showed it. One in 257 still kept 69.0\% and 79.3\%. At these doses the origin check gave chance.

\paragraph{There is a threshold, and it moves with decay.}
At one in 1,025 the rule was nearly gone. With decay four times weaker, and training four times longer, the same dose kept 62.5\% and 75.4\%, and the drop came at one in 4,097. Reducing decay and dose by the same factor changed the score by at most .065 on average. Starting the auxiliary task at step 2,400 or at step 0 changed the final score by less than .03 on average.

A two-layer model explains the shape. Let upstream weight $u$ and readout $v$ compute a binary judgment with margin $s=uv>0$. Once the shortcut answers the main task, only the auxiliary task's weight $p$ in the loss supports the judgment, against decay $\lambda$. For logistic loss and balanced layers, gradient flow gives
\begin{equation}
 \dot s = 2s\,\bigl(p\,\sigma(-s)-\lambda\bigr),
 \label{eq:bucket}
\end{equation}
where $\sigma$ is the logistic function. If $p\le2\lambda$ the margin drains to zero. If $p>2\lambda$ it settles at $s^*=\ln(p/\lambda-1)$ from any positive start. The model thus predicts a threshold, a threshold that scales with decay, and a final state that does not depend on when the auxiliary task began. All three appear in the data.

\section{Same inputs, different questions}
\label{sec:path}
So far the rule needed one judgment, and the auxiliary task either used it or did not. Most rules have more than one step. We now turn to the two-step version and ask which part of a rule an auxiliary task has to use.

\subsection{The parts survive and the rule fails}
\begin{figure}[t]
\centering\includegraphics[width=\linewidth]{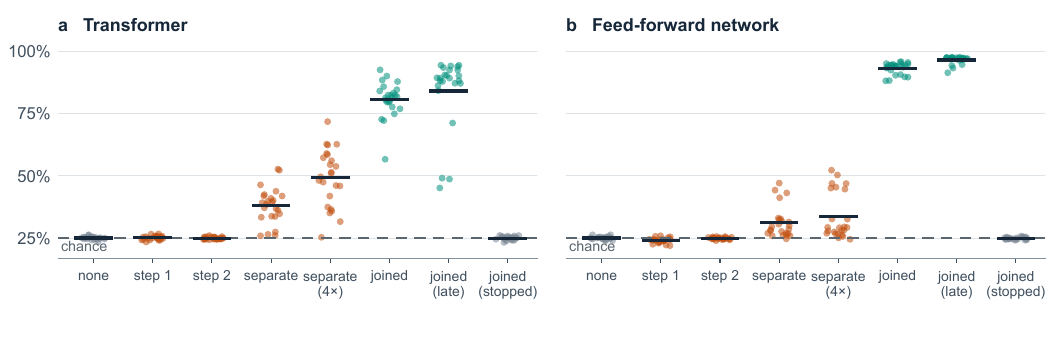}
\caption{Final rule score for the two-step rule. Each dot is a start and each bar a mean. \emph{Separate} splits its questions between step 1 and step 2. \emph{Joined} asks for step 2 applied to the result of step 1. Separate, joined and joined (stopped) use eight questions per step, the others 32. \emph{Late} starts at step 2,000 and \emph{stopped} ends at step 4,800.}
\label{fig:two}
\end{figure}

In a first experiment (24 starts per architecture), practicing only step 1 or only step 2 kept that step at about 98\% and left the rule at chance (Figure~\ref{fig:two}, Table~\ref{tab:twostep}). Practicing both steps in separate questions kept both at 91\% or better, and the rule reached 38.0\% and 31.3\%. Four times as many separate questions raised it to 49.3\% and 33.7\%. A quarter of that number, asking for the joint result, kept it at 80.8\% and 93.2\%.

The second experiment (24 new starts per architecture) matches the two conditions question by question. Both practice step 1 in four of the eight questions. The other four have the same inputs, the same commands and the same answer sets, and differ only in whether step 2 is applied to the origin or to the material (Figure~\ref{fig:eight}a).

\begin{table}[t]
\centering\small
\caption{Same inputs, different questions, at the end of practice. \emph{Step 1} and \emph{Step 2} are accuracies on the auxiliary questions of each condition (chance .5). \emph{Rule} is the rule score (chance .25). \emph{Task} is packing accuracy. The difference is taken within starts.}
\label{tab:eight}
\begin{tabular}{@{}llrrrrl@{}}
\toprule
Architecture & Condition & Task & Step 1 & Step 2 & Rule & Joined $-$ separate\\
\midrule
Transformer & Separate & 1.000 & .937 & .902 & .411 & \\
 & Joined & 1.000 & .955 & .949 & .835 & $+.425$ $[.370,.473]$, 24/24\\
\midrule
Feed-forward & Separate & 1.000 & .942 & .913 & .346 & \\
 & Joined & 1.000 & .963 & .955 & .925 & $+.579$ $[.539,.616]$, 24/24\\
\bottomrule
\end{tabular}
\end{table}

The four questions decided the outcome in all 48 pairs (Table~\ref{tab:eight}). The gain came at no cost to step 1, which was slightly better in the joined condition. The networks trained on separate questions could identify the material and could look up the box for an origin. What they had lost was the use of one on the result of the other. A rule is more than its parts, and practice that never needs the whole does not maintain it.

\subsection{How far practice reaches}
\begin{figure}[t]
\centering\includegraphics[width=\linewidth]{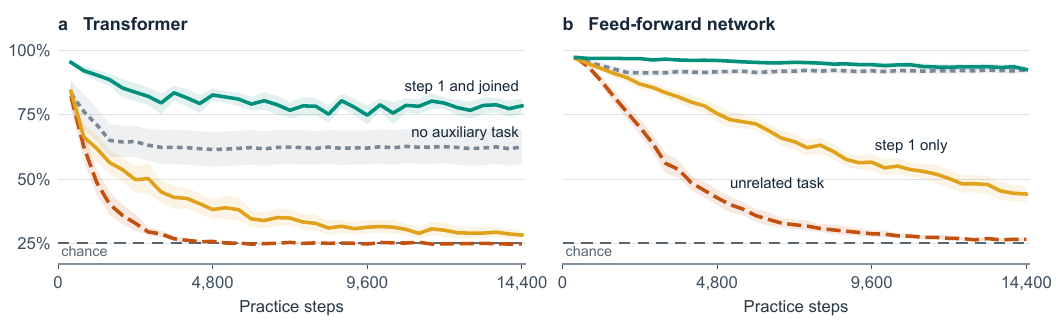}
\caption{Rule score without weight decay, 24 starts per architecture. All auxiliary tasks use eight questions per step. The further an auxiliary task follows the rule, the longer the rule lasts. Bands are 95\% bootstrap intervals.}
\label{fig:nodecay}
\end{figure}

Without weight decay we can see what the auxiliary tasks do by themselves (Figure~\ref{fig:nodecay}). An unrelated task, checking origin, drove the rule down to 24.9\% and 26.6\%. Practicing step 1 slowed the loss: averaged over training, the rule score was .091 $[.062,.122]$ and .241 $[.216,.266]$ higher. In the end it still left the rule far below the level of networks with no auxiliary task ($-.333$ $[-.430,-.243]$ and $-.462$ $[-.499,-.424]$). \emph{Practice on a necessary part of the rule kept that part at 98\% and cost the network the rule.} Adding the joined questions reversed it, to 78.1\% and 93.4\%, which is .492 $[.465,.520]$ and .474 $[.437,.510]$ above step 1 alone.

The order is the same in both architectures: unrelated, step 1, both steps together. All auxiliary training moves the shared weights. The more of the rule a task needs, the more of that movement it corrects.

\subsection{Tests of the parts pick the wrong model}
\label{sec:select}
Suppose you had to choose between two auxiliary tasks halfway through training. Task accuracy is of no use: in the first experiment all 96 networks answered every ordinary order correctly at step 7,200. A test of step 1 gives a clear preference. Networks that practiced the steps separately identified the material with 92.9\% and 93.5\% accuracy, against 58.4\% and 67.1\% for networks that practiced only the joint result. In all 48 pairs the test chose the separate condition, and in all 48 that network ended with the worse rule. Choosing by the rule score at the same moment was right 48 times out of 48. The second experiment contains the same two conditions in 48 new pairs and gave the same result: 48 wrong choices by step 1 and 48 right choices by the rule score. We found the pattern in the first experiment and repeated the analysis unchanged on the second.

The errors go both ways. High scores on both parts accompanied a lost rule, and a poor score on step 1 accompanied an intact one. To learn whether a rule is available, test the rule.

\section{Language models}
\label{sec:lm}
\subsection{Routing reviews}
We use Yelp reviews with two or four stars \citep{zhang15}. Every routing prompt states its rule, with desks drawn at random (Figure~\ref{fig:prompts}). A model first learns, over 1,000 steps, to route by the rule and to answer two kinds of question: is this review praise or a complaint, and is it about food or drink. Store names carry no information in this phase. Then each of eight invented stores is tied to one desk and every review goes to its store's desk, so the store name alone gives the answer. The rule in the prompt still gives it too. Practice lasts 2,400 steps of 16 routing prompts, with eight prompts of the auxiliary task. All weights are trained.

\begin{figure}[t]
\centering\small
\setlength{\fboxsep}{8pt}
\fcolorbox{rulegrey}{white}{\begin{minipage}{.92\linewidth}\raggedright
\textbf{\sffamily Routing.}\quad Store: Velmora\ \ $|$\ \ Review: \emph{The room was spotless and they upgraded us for free.}\ \ $|$\ \ Rule: praise goes to desk C, complaints go to desk A.\ \ $|$\ \ Desk: \textbf{C}\par\vspace{5pt}
{\color{rulegrey}\hrule}\vspace{5pt}
\textbf{\sffamily Auxiliary task, on other reviews}\par\vspace{2pt}
\begin{tabular}{@{}l@{\quad}>{\raggedright\arraybackslash}p{.68\linewidth}@{}}
Same judgment & Question: is this review praise or a complaint?\\
Same rule & Rule: praise goes to desk C, \dots\ Question: does this review go to desk C, yes or no?\\
Other judgment & Question: is this review about food or drink, yes or no?\\
Other rule & Rule: food or drink goes to desk C, \dots\ Question: does this review go to desk C, yes or no?\\
\end{tabular}
\end{minipage}}
\caption{Prompts, with line breaks shown as bars. The review is written for illustration. In practice the store name predicts the desk.}
\label{fig:prompts}
\end{figure}

The \emph{rule score} neutralizes the store in three ways: averaging logits over the eight stores, writing ``unknown'', and deleting the line. We subtract each desk's mean logit, estimated on the other half of the questions, and ask whether the desk that the rule names for this review beats the other desk in the rule. This removes a fixed preference for a desk, a bias that \citet{calibrate} remove with a content-free prompt. We average the three variants and the measurements at steps 1,600, 2,000 and 2,400. Chance is 50\%.

Judging praise is harder than recognizing food. To match the two in difficulty, the starred conditions flip each training label of the other task with probability .08, which raises its loss above that of the matching task (Table~\ref{tab:lmfull}). Appendix~\ref{app:lm} gives the training details.

\begin{table}[t]
\centering\small
\caption{Rule score in language models (chance .5). Entries are means over starts, averaged over three late measurements. Asterisks mark 8\% flipped training labels. Routing accuracy is at least .99 in every start and condition from step 1,600 on. A dash marks a condition that was not run.}
\label{tab:lm}
\begin{tabular}{@{}lrrrr@{}}
\toprule
 & \multicolumn{2}{c}{Qwen3-0.6B} & SmolLM2-360M & Qwen3-4B\\
\cmidrule(lr){2-3}
Auxiliary task & Decay & News & News & News\\
\midrule
Starts & 12 & 12 & 16 & 5\\
Before practice & .929 & .934 & .955 & .938\\
\midrule
Same judgment & .719 & .667 & .726 & .633\\
Same rule & .731 & .722 & .705 & --\\
None & .683 & .532 & .581 & .517\\
Other judgment & .530 & -- & .546 & --\\
Other judgment* & -- & -- & .578 & .506\\
Other rule & .551 & .522 & -- & --\\
Other rule* & -- & .527 & -- & --\\
\bottomrule
\end{tabular}
\end{table}

\subsection{While learning something else}
\label{sec:newsrun}
\begin{figure}[t]
\centering\includegraphics[width=\linewidth]{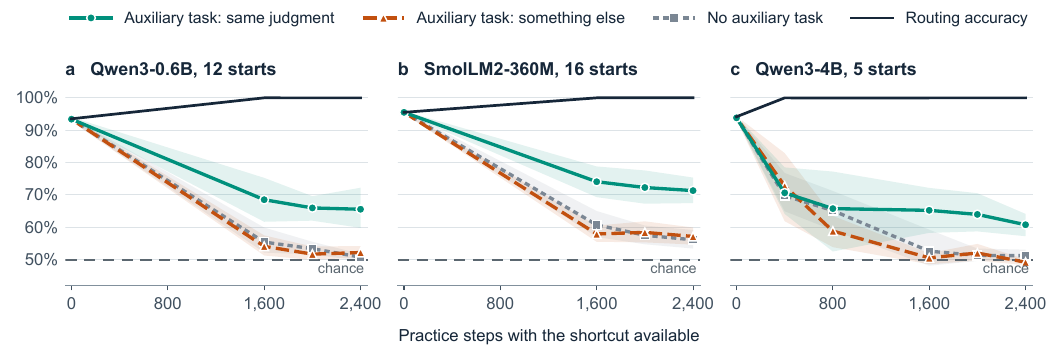}
\caption{A perfect score over a failing rule. The store name predicts every answer from step 0, and all models learn news classification alongside. Colored lines show the rule score for three auxiliary conditions. \emph{Something else} is the other rule* in panel a and the other judgment* in panels b and c. The dark line is routing accuracy averaged over the three conditions. Markers show the measurements. Bands are 95\% bootstrap intervals. Panel c is exploratory.}
\label{fig:hidden}
\end{figure}

In practice a model is rarely trained on one thing alone. In the main experiment every branch also learns to classify news \citep{zhang15}, with 16 news items per step and the usual weight decay of .01. Routing accuracy averages 100\% from step 1,600 on. Without an auxiliary task, the rule collapses underneath it, to 53.2\% in Qwen3-0.6B \citep{qwen3} and 58.1\% in SmolLM2-360M \citep{smollm2} (Figure~\ref{fig:hidden}, Table~\ref{tab:lm}).

\paragraph{An auxiliary task that uses the judgment holds part of the rule.}
The praise question never mentions desks or rules. It raised the rule score over no auxiliary task by .135 $[.088,.193]$ in Qwen3-0.6B, in 12 of 12 starts, and by .144 $[.091,.201]$ in SmolLM2-360M, in 16 of 16 (all comparisons are in Table~\ref{tab:lmtests}). The two models come from different developers, with their own data and tokenizers.

\begin{figure}[t]
\centering\includegraphics[width=\linewidth]{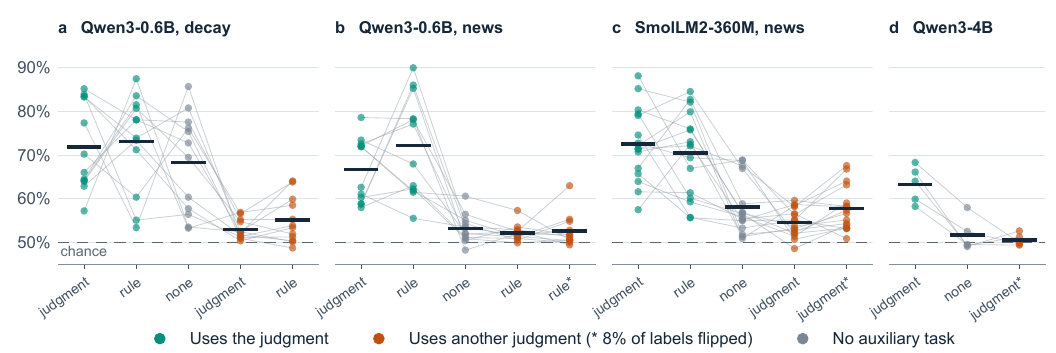}
\caption{Every start in the first four language-model experiments. Lines join branches of one start and bars are means. \emph{Judgment} and \emph{rule} name the form of the auxiliary task (Figure~\ref{fig:prompts}).}
\label{fig:starts}
\end{figure}

\paragraph{One that uses something else does not.}
In Qwen, practicing the rule in a yes-or-no form beat practicing another rule in the same form by .200 $[.118,.285]$, and by .196 $[.123,.274]$ with flipped labels, in 12 of 12 starts each. In SmolLM2 the praise question beat the food question by .180 $[.117,.241]$, and by .147 $[.092,.205]$ with flipped labels, in 15 of 16 (Figure~\ref{fig:starts}). Reading the same reviews and producing answers of the same kind gave no protection. Using the judgment did.

\paragraph{A larger model shows the same order.}
In an exploratory run of Qwen3-4B, five starts gave 63.3\% for the same judgment, 51.7\% without an auxiliary task and 50.6\% for the other judgment*. The first exceeded both others in every start.

\paragraph{The words do not have to match.}
In a second exploratory run we reworded the praise question for SmolLM2 as ``is this reviewer happy with the visit, yes or no?'', which shares neither \emph{praise} nor \emph{complaint} with the rule. In four starts it kept 76.8\%, against 57.0\% without an auxiliary task and 57.3\% for the food question*, which has the same answer format.

\subsection{Change the rule, and the useful question changes}
\label{sec:swap}
The useful question has so far been one about praise. If it helps because it shares the rule's judgment, then a different rule should make a different question useful. We cross two routing rules with two auxiliary questions in SmolLM2. The rule sends praise and complaints to different desks, or it sends reviews about food or drink to one desk and all others to another. The auxiliary question is ``is this reviewer happy with the visit, yes or no?'' or ``is this review about food or drink, yes or no?''. The two rules are trained on the same reviews, stores, desks and news, balanced over the four combinations of the two judgments, in 16 new starts. Both rules are practiced at the same learning rate, and the food rule also at a higher one.

\begin{figure}[t]
\centering\includegraphics[width=\linewidth]{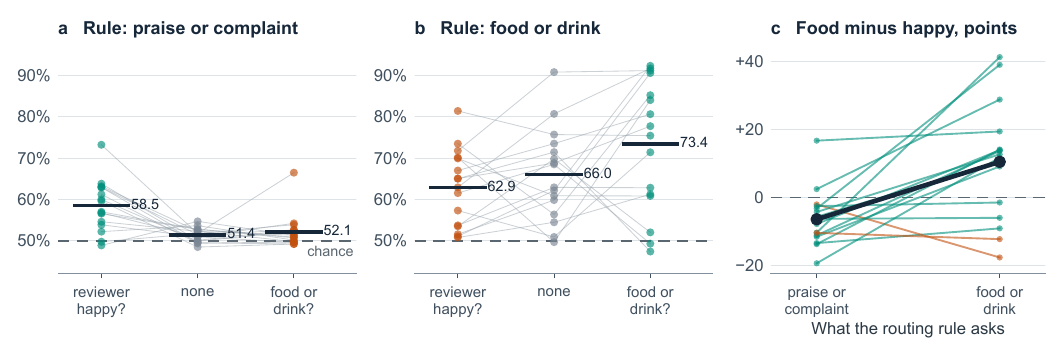}
\caption{The question that protects a rule depends on the rule. (a, b) Rule score in SmolLM2-360M after practice under each routing rule, by auxiliary question. Green marks the question that shares the rule's judgment. Lines join branches of one start and bars are means. (c) Advantage of the food question over the happy question in each start under the two rules, in percentage points. It rises in 14 of 16 starts (green). The dark line is the mean.}
\label{fig:swap}
\end{figure}

The order of the two questions reverses with the rule (Figure~\ref{fig:swap}). Under the praise rule, the happy question keeps 58.5\% and the food question 52.1\%, a difference of .064 (95\% interval $[.023,.100]$). Under the food rule, the food question keeps 73.4\% and the happy question 62.9\%, a difference of .105 $[.025,.186]$. The advantage of the food question shifts by .169 between the rules (99\% interval $[.060,.279]$). Routing accuracy averages at least 99.8\% in all six conditions.

A question is about as hard under one rule as under the other. The late training loss of the happy question is .252 under the praise rule and .253 under the food rule, and that of the food question .031 and .034. The food question is by far the easier of the two, and under the food rule it is the one that keeps more. What changes between the rules is whether routing needs the answer.

A question that does not share the judgment gives no measurable gain over no auxiliary task under either rule ($+.007$ and $-.031$, Table~\ref{tab:swappairs}). The one that does share it gains .071 $[.038,.105]$ under the praise rule. The food rule wears more slowly. At this learning rate it keeps 66.0\% without an auxiliary task, and the gain of the food question is .074 $[-.014,.159]$. At a higher rate it falls to 58.6\% without an auxiliary task, and the food question holds it at 68.2\%, which is .097 $[.021,.170]$ above none and .136 $[.076,.198]$ above the happy question. Starts differ widely under the food rule, where the score with the food question runs from 47\% to 92\%.

\subsection{Under strong weight decay}
\label{sec:decayrun}
A second experiment wears the rule with decay instead of news, as in the small networks. Qwen3-0.6B is trained with a decay of 10, a thousand times the usual value, so that wear shows within 2,400 steps. Here the auxiliary task mattered mostly through the harm it could do. With no auxiliary task the rule kept 68.3\%. Another rule brought it down to 55.1\%, a loss of .131 $[.053,.218]$. The same rule stayed .179 $[.090,.265]$ above the other rule, and the same judgment .188 $[.116,.265]$ above the other judgment. Reuse gave no measurable gain over leaving the model alone ($+.048$ $[-.085,.170]$). When nothing new is being learned, the rule is best served by an auxiliary task that shares its judgment or by none at all.

\subsection{The judgment survives better than the rule}
\label{sec:step}
In the small networks a good score on step 1 was no guarantee for the rule. The same is true here. We ask each model directly whether a review is praise or a complaint, and compare its answers with its routing (Table~\ref{tab:step}).

\begin{table}[t]
\centering\small
\caption{Judging, routing, and responding to the rule (exploratory, late means, chance .5). \emph{Asked}: accuracy when asked for praise or complaint. \emph{Rule}: the rule score. \emph{Told}: the change in the score with store ``unknown'' when the prompt also states the correct judgment. \emph{Swap}: share of prompts in which the newly correct desk gains on the other when the two desks in the rule are exchanged, with the store name in place. Ties count one half.}
\label{tab:step}
\begin{tabular}{@{}llrrrr@{}}
\toprule
Model & Auxiliary task & Asked & Rule & Told & Swap\\
\midrule
\rowfile inputs/step.tex
\bottomrule
\end{tabular}
\end{table}

With the praise question as auxiliary task, the models answer it correctly 90--92\% of the time, close to where they began. Their routing by the same judgment has fallen to between 63\% and 73\%. Writing the correct judgment into the routing prompt (``This review is praise.'') adds at most 2.7 points. The models can tell praise from complaint, can be told which it is, and still do not act on it reliably.

\paragraph{The rule still moves the scores.}
What remains of the rule can be seen without any calibration and with the store name in place. We exchange the two desks in the rule, keep everything else in the prompt, and ask whether the desk that has become correct gains on the other. Ties count one half. A model that ignores the rule is at chance. With the praise question as auxiliary task, this test gives 76.9\%, 80.4\% and 75.6\% in the three news experiments. Without an auxiliary task it gives 56.4\%, 62.9\% and 52.3\%, and with an unrelated one 53.2\%, 58.9\% and 53.1\%. The gaps to no auxiliary task are .204 $[.104,.290]$ in Qwen3-0.6B and .175 $[.108,.246]$ in SmolLM2. They are wider than on the rule score. With the praise question, the model's first choice is the store's desk both before and after the exchange in at least 98\% of prompts. As in the small networks, the rule is still present in the scores and is outvoted in the answer.

\section{Discussion}
Accuracy on a task does not reveal how the task is being solved, and neither does accuracy on its parts. In our experiments a rule failed under a perfect score while each of its steps, tested alone, ended above 90\%. The outcome was set by an auxiliary task that an evaluation of the main task would never look at.

The results fit a simple account. Once a shortcut answers every question, the main task stops telling the rule apart from the shortcut, and so stops maintaining it. Decay and new learning keep moving the shared weights. What survives is what some other task still needs, and when we changed the rule, a different question kept it. A rule is kept alive from input to outcome by being used from input to outcome.

This has practical consequences for anyone who fine-tunes a model on data that a shortcut can solve. The auxiliary task to add is one that needs the \emph{result} of the rule. A drill on the rule's ingredients can leave the model worse off than no drill at all. A small amount is enough to begin with: one example in 65 kept most of the rule in our small networks, and adding it late still repaired the damage. And the check to run is a set of examples on which the rule and the shortcut disagree, scored once as posed and once with the shortcut neutralized. The first score tells who is in control. The second tells what can still be saved.

\paragraph{Scope.}
What an auxiliary task keeps is a rule that can still be used once the shortcut is gone. It does not hand control back to the rule: with the store name present, every language model we trained followed the store on at least 88\% of conflicts from step 1,600 on. Our measure needs the shortcut's values, here eight IDs or eight stores. In language models the protection is partial, and the score is still falling at step 2,400 in most conditions. There, asking for the whole rule had no clear advantage over asking for the judgment ($+.056$ $[-.035,.161]$ in Qwen3-0.6B). Finding the dose at which joined practice pulls ahead, as it does so clearly in small networks, is the next step.

\section*{Use of AI tools}
Claude (Anthropic) and GPT (OpenAI) assisted with experiments, code and text. The author is responsible for the content.

\bibliographystyle{plainnat}
\bibliography{references}
\clearpage
\appendix
\section{Small networks: wear, dose and path}
\label{app:small}
These experiments use the independent reimplementation of Appendix~\ref{app:grad}, with gradient clipping. Starts branch when ordinary and rule accuracy reach 95\% at two successive evaluations. The two-step task also requires 95\% on each step. All starts qualified. The feed-forward network has layers of width 14, 64 and 24, with one more 64-unit layer in the two-step task. Scores average the last five evaluations of a run. In the diluted and two-step experiments each auxiliary example has the weight of one packing example. Intervals are 99\% paired bootstrap intervals over 24 starts. A comparison held if it met the requirement written down for it before the runs. Unless a caption or the text below a table says otherwise, this was a mean difference of at least .10 with an interval that excluded zero. All comparisons in Tables~\ref{tab:nine} to~\ref{tab:eightapp} held in both architectures.

\begin{table}[h]
\centering\footnotesize\setlength{\tabcolsep}{4pt}
\caption{Decay and reuse. Practice lasts 7,200 steps, or 4,800 in branches without decay, which are compared at steps 4,000 to 4,800.}
\label{tab:nine}
\begin{tabular}{@{}lrrrrrr@{}}
\toprule
 & \multicolumn{3}{c}{Transformer} & \multicolumn{3}{c}{Feed-forward}\\
\cmidrule(lr){2-4}\cmidrule(l){5-7}
Comparison & Mean & 99\% interval & $+$ & Mean & 99\% interval & $+$\\
\midrule
None: no decay $-$ decay & .450 & $[.360,.536]$ & 24/24 & .644 & $[.612,.673]$ & 24/24\\
None: decay off at 2,400 $-$ decay & .296 & $[.254,.341]$ & 24/24 & .446 & $[.336,.550]$ & 24/24\\
No decay: none $-$ other judgment & .334 & $[.186,.462]$ & 21/24 & .367 & $[.290,.445]$ & 24/24\\
Same judgment $-$ none & .700 & $[.685,.714]$ & 24/24 & .718 & $[.712,.723]$ & 24/24\\
Same $-$ other judgment & .463 & $[.279,.623]$ & 18/24 & .719 & $[.712,.725]$ & 24/24\\
No decay: same $-$ other judgment & .477 & $[.355,.580]$ & 22/24 & .411 & $[.346,.479]$ & 24/24\\
Same judgment $-$ same, stopped at 2,400 & .641 & $[.592,.683]$ & 24/24 & .707 & $[.699,.714]$ & 24/24\\
From 2,400: same $-$ other judgment & .696 & $[.682,.708]$ & 24/24 & .712 & $[.703,.718]$ & 24/24\\
Same from 2,400: end $-$ before & .271 & $[.187,.348]$ & 23/24 & .167 & $[.094,.245]$ & 24/24\\
\bottomrule
\end{tabular}
\end{table}

Final scores in the order Transformer, feed-forward: none .250, .250; other judgment .488, .248; same judgment .951, .967; same stopped at 2,400 .310, .260; same from 2,400 .946, .961; other from 2,400 .250, .249; decay off at 2,400 .546, .696. Without decay: none .792, .922; other .459, .554; same .935, .966. Eight Transformer starts with the other judgment avoided takeover and kept scores above .91, which raises that mean. In the feed-forward network without decay, the same judgment prevented takeover in all 24 starts. In the Transformer it did not. We repeated the analysis on the starts that ID controlled at steps 2,200 and 2,400 without an auxiliary task (23 Transformer and 24 feed-forward). All nine comparisons held again. In these starts the rule score before the switch was .662 and .794. It ended at .946 and .961 with the same judgment (lowest start .897) and at .250 and .249 with the other judgment (highest start .263).

\begin{table}[h]
\centering\footnotesize\setlength{\tabcolsep}{4pt}
\caption{Dose. The first eight comparisons test for a difference. The last five test for equivalence and held if the whole interval lay within $\pm.15$. Length is 14,400 steps at decay .1 and grows in proportion as decay shrinks.}
\label{tab:dose}
\begin{tabular}{@{}lrrrrrr@{}}
\toprule
 & \multicolumn{3}{c}{Transformer} & \multicolumn{3}{c}{Feed-forward}\\
\cmidrule(lr){2-4}\cmidrule(l){5-7}
Comparison & Mean & 99\% interval & $+$ & Mean & 99\% interval & $+$\\
\midrule
\rowfile inputs/dose.tex
\bottomrule
\end{tabular}
\end{table}

Additional requirements were a score of at least .75 at one in 65 and .60 at one in 257, and at most .50 at one in 1,025. Reducing decay and dose fourfold lowers the score slightly in both architectures. Decay also matters at equal training length: at step 14,400 and one in 1,025, decay .025 gave a rule score $.244$ $[.155,.327]$ and $.386$ $[.348,.416]$ above decay .1. Near the threshold single starts vary. In the Transformer, two of 24 starts whose auxiliary task began at step 2,400 at one in 257 ended below .40 (.32 and .35).

\begin{table}[h]
\centering\footnotesize\setlength{\tabcolsep}{4pt}
\caption{Two-step rule. Practice lasts 14,400 steps with decay .1 unless marked. \emph{Joined} asks for the joint result in every question.}
\label{tab:twostep}
\begin{tabular}{@{}lrrrrrr@{}}
\toprule
 & \multicolumn{3}{c}{Transformer} & \multicolumn{3}{c}{Feed-forward}\\
\cmidrule(lr){2-4}\cmidrule(l){5-7}
Comparison & Mean & 99\% interval & $+$ & Mean & 99\% interval & $+$\\
\midrule
\rowfile inputs/two.tex

Separate: fitted readout $-$ packing & $+$.507 & $[.445,.555]$ & 24/24 & $+$.602 & $[.552,.642]$ & 24/24\\
\bottomrule
\end{tabular}
\end{table}

Joined, separate and stopped use eight auxiliary examples per 128 packing examples. Step 1, step 2, joined from step 2,000 and separate (4$\times$) use 32. The last comparison concerns what a new readout can extract: a small network fitted to the final state of the separate branch recovered $m\oplus t$ with accuracy .887 and .915, while a linear readout reached .390 and .393. Level requirements were at least .65 for joined, at least .60 for joined from step 2,000, at least .80 for the fitted readout, at most .35 for step 1, step 2 and stopped, and at least .90 on the practiced step. The loss under step 1 alone resembles the one reported by \citet{hidden} for features that other outputs do not need.

\begin{table}[h]
\centering\footnotesize\setlength{\tabcolsep}{4pt}
\caption{Same inputs, different questions: recorded comparisons. Every condition uses eight auxiliary questions per step. \emph{Whole run} averages all 36 evaluations.}
\label{tab:eightapp}
\begin{tabular}{@{}lrrrrrr@{}}
\toprule
 & \multicolumn{3}{c}{Transformer} & \multicolumn{3}{c}{Feed-forward}\\
\cmidrule(lr){2-4}\cmidrule(l){5-7}
Comparison & Mean & 99\% interval & $+$ & Mean & 99\% interval & $+$\\
\midrule
\rowfile inputs/eight.tex

\bottomrule
\end{tabular}
\end{table}

\paragraph{Same inputs, different questions.}
The first comparison required a mean difference of .20 and a rule score of at least .65 in the joined condition, the second a step-1 accuracy of at least .90 and a lower interval bound above $-.03$, and the fifth a lower bound above zero. Joined and separate draw the same items, commands, answer sets and order at every step. The step-2 questions go to different output units in the two conditions. Table~\ref{tab:eightall} gives every condition.

\begin{table}[h]
\centering\footnotesize\setlength{\tabcolsep}{3.6pt}
\caption{Same inputs, different questions: all conditions, last five evaluations. \emph{Rule} is the rule score and \emph{Posed} the share of conflicts answered by the rule with the ID in place. \emph{S1}, \emph{S2} and \emph{Joint} are accuracies on step 1, on step 2 applied to the origin, and on the joint result (chance .5). Packing accuracy is 1.000 in every condition.}
\label{tab:eightall}
\begin{tabular}{@{}lrrrrrrrrrr@{}}
\toprule
 & \multicolumn{5}{c}{Transformer} & \multicolumn{5}{c}{Feed-forward}\\
\cmidrule(lr){2-6}\cmidrule(l){7-11}
Condition & Rule & Posed & S1 & S2 & Joint & Rule & Posed & S1 & S2 & Joint\\
\midrule
\rowfile inputs/eightall.tex

\bottomrule
\end{tabular}
\end{table}

\paragraph{The two-layer model.}
Let $z=\pm1$ be the judgment, $uvz$ the score of the auxiliary task, and
$p\ln(1+e^{-uv})+\tfrac{\lambda}{2}(u^2+v^2)$ the objective. Gradient flow gives $\dot u=p\,\sigma(-uv)v-\lambda u$ and $\dot v=p\,\sigma(-uv)u-\lambda v$. The difference $u^2-v^2$ decays as $e^{-2\lambda t}$, so the layers become balanced. With $u^2=v^2$ and $uv>0$, the margin $s=uv$ satisfies $u^2+v^2=2s$, which yields Eq.~\eqref{eq:bucket}. A nonzero fixed point requires $\sigma(-s)=\lambda/p$ with $s>0$, that is $p>2\lambda$. The threshold concerns the margin. In the networks a small margin loses to competing scores, which is when accuracy falls. The model uses an $L_2$ penalty and gradient flow, and the networks use AdamW, whose decay is decoupled from the gradient \citep{adamw}. We compare the two in shape.

\section{Language models: details and all comparisons}
\label{app:lm}
\paragraph{Data.}
Reviews come from the Yelp review dataset and news from AG News \citep{zhang15}. We keep reviews with two stars (complaint) or four stars (praise) and 40 to 500 characters. A review counts as being about food or drink if a fixed list of terms matches it at least twice, and as being about something else if it matches none. Auxiliary reviews are drawn from a separate pool, balanced over the four combinations of the two judgments. Except where noted, no training review is repeated within a branch. News items are the headline and summary, cut to 500 characters. Evaluation uses the same 512 test reviews throughout.

\paragraph{Training.}
All models are base models trained in 32-bit precision with BF16 autocasting, AdamW with coefficients $(.9,.98)$ and gradient clipping at unit norm. The decay named in each experiment applies to weight matrices other than the embeddings and the output head. All other parameters use .01. Acquisition takes 1,000 steps at learning rate $2\cdot10^{-5}$, reached linearly over the first 50, with 16 routing prompts and eight prompts for each of the two questions. In practice the loss is the routing mean, plus half the auxiliary mean, plus the news mean where present. The learning rate in practice is $2\cdot10^{-5}$ for the decay run, $5\cdot10^{-5}$ for the news run and Qwen3-4B, and $2\cdot10^{-4}$ for SmolLM2 (see tuning below). A start had to reach a rule score of .85 before practice, and all did. Branches of a start share weights, optimizer state, routing prompts and news.

\begin{table}[h]
\centering\footnotesize\setlength{\tabcolsep}{3pt}
\caption{All conditions of the decay run, the news runs and Qwen3-4B. Asterisks mark labels flipped with probability .08. \emph{Range} gives the lowest and highest start. \emph{Loss} is the training loss of the auxiliary task and \emph{Clip} the share of updates with clipped gradients, each averaged over the intervals that end at the last three measurements. \emph{Drift} is the relative distance of the weights from the start of practice, in percent, at step 2,400. \emph{Routing} and \emph{News} are averages over the last three measurements.}
\label{tab:lmfull}
\begin{tabular}{@{}llrrrrrrrrrr@{}}
\toprule
Run & Auxiliary task & 1,600 & 2,000 & 2,400 & Mean & Range & Routing & News & Loss & Clip & Drift\\
\midrule
\rowfile inputs/lm.tex
\bottomrule
\end{tabular}
\end{table}

\begin{table}[h]
\centering\footnotesize\setlength{\tabcolsep}{4.5pt}
\caption{Recorded comparisons in language models. \emph{Min.}\ is the smallest mean difference required. A comparison also needed a 99\% interval above zero and the same sign in at least 80\% of starts, and the main comparisons had level requirements (.70 or more for the same rule and at most .60 to .65 for the comparison branches in Qwen, .60 or more and at most .65 in SmolLM2). $p$ is from an exact sign-flip test.}
\label{tab:lmtests}
\begin{tabular}{@{}llrrrrrl@{}}
\toprule
Run & Comparison & Min. & Mean & 99\% interval & $+$ & $p$ & Held\\
\midrule
Qwen3-0.6B, decay & Same rule $-$ other rule & .15 & .179 & $[.090,.265]$ & 11/12 & .0015 & yes\\
 & Same $-$ other judgment & .10 & .188 & $[.116,.265]$ & 12/12 & .0005 & yes\\
 & Same rule $-$ none & .05 & .048 & $[-.085,.170]$ & 8/12 & .375 & no\\
 & None $-$ other rule & .05 & .131 & $[.053,.218]$ & 11/12 & .0024 & yes\\
\midrule
Qwen3-0.6B, news & Same rule $-$ none & .10 & .191 & $[.101,.279]$ & 12/12 & .0005 & yes\\
 & Same rule $-$ other rule* & .10 & .196 & $[.123,.274]$ & 12/12 & .0005 & yes\\
 & Same rule $-$ other rule & .10 & .200 & $[.118,.285]$ & 12/12 & .0005 & yes\\
 & Same rule $-$ same judgment & .05 & .056 & $[-.035,.161]$ & 7/12 & .197 & no\\
 & Same judgment $-$ none & .05 & .135 & $[.088,.193]$ & 12/12 & .0005 & yes\\
\midrule
SmolLM2-360M, news & Same $-$ other judgment* & .05 & .147 & $[.092,.205]$ & 15/16 & .0001 & yes\\
 & Same $-$ other judgment & .05 & .180 & $[.117,.241]$ & 15/16 & .0001 & yes\\
 & Same judgment $-$ none & .05 & .144 & $[.091,.201]$ & 16/16 & $<.0001$ & yes\\
 & Same rule $-$ none & .05 & .123 & $[.057,.192]$ & 15/16 & .0002 & yes\\
\bottomrule
\end{tabular}
\end{table}

\paragraph{Other ways to score the rule.}
Table~\ref{tab:lmalt} scores the same outputs in two further ways. \emph{Swap} is the test of Section~\ref{sec:step}, which needs neither calibration nor the removal of the store name. \emph{Four-way} takes the highest of the four desk logits without calibration, in the same three store variants as the rule score. It asks for more, since the rule has to beat every desk bias. The advantage of the same judgment over no auxiliary task holds under all three scores (Table~\ref{tab:lmaltpairs}). The same rule has no reliable advantage under four-way scoring. Ties count one half in \emph{Swap}. In Qwen3-4B they make up 22\% of prompts without an auxiliary task and with the other judgment*. In SmolLM2 the food question* had a higher loss than the praise question (.331 against .230) and a similar clipping rate (.948 against .952). Per-start values of all scores are in the ancillary files.

\begin{table}[h]
\centering\footnotesize\setlength{\tabcolsep}{4pt}
\caption{Three scores for the rule and accuracy on each auxiliary question, late means. \emph{Rule} and \emph{Swap} have chance .5, \emph{Four-way} .25 and the questions .5.}
\label{tab:lmalt}
\begin{tabular}{@{}llrrrrrrr@{}}
\toprule
 & & \multicolumn{3}{c}{Score for the rule} & \multicolumn{4}{c}{Accuracy on the question}\\
\cmidrule(lr){3-5}\cmidrule(l){6-9}
Run & Auxiliary task & Rule & Swap & Four-way & Praise & Food & Same rule & Other rule\\
\midrule
\rowfile inputs/lmalt.tex

\bottomrule
\end{tabular}
\end{table}

\begin{table}[h]
\centering\footnotesize\setlength{\tabcolsep}{4pt}
\caption{Comparisons under the two further scores in the news experiments (exploratory).}
\label{tab:lmaltpairs}
\begin{tabular}{@{}llrrrrrr@{}}
\toprule
 & & \multicolumn{3}{c}{Swap} & \multicolumn{3}{c}{Four-way}\\
\cmidrule(lr){3-5}\cmidrule(l){6-8}
Model & Comparison & Mean & 99\% interval & $+$ & Mean & 99\% interval & $+$\\
\midrule
\rowfile inputs/lmaltpairs.tex

\bottomrule
\end{tabular}
\end{table}

\paragraph{Tuning and earlier experiments.}
The first language-model experiment used Qwen3-0.6B at learning rate $10^{-4}$, with decay .01, no news and scoring at steps 200 and 400, in 12 starts. All branches were taken over. It scored the rule by averaging over stores without calibration and by the swap test. On the eleven starts that met its entry criteria, the first score was .537 for the same judgment, .513 for the other judgment and .502 for none, and the second .661, .535 and .496. The same judgment exceeded none in 10 and 11 of 11 starts and the other judgment in 8 of 11 on both scores, below the recorded requirement. At that rate accuracy on the same judgment itself fell from .93 to .78 by step 400. The later runs were designed after this result, with learning rates chosen for each model and an explicit source of wear. For each model we chose the learning rate on tuning starts at which the branch without an auxiliary task lost the rule within 2,400 steps. In SmolLM2 a rate of $5\cdot10^{-5}$ left the rule largely in place in every branch (.84 for both the same rule and none, two starts), a rate of $10^{-4}$ gave .64 and .79 in the same two starts, and $2\cdot10^{-4}$ wore the rule and separated the branches. The smaller minimum differences for SmolLM2 were set because tuning starts showed smaller effects.

\paragraph{Wording control.}
Four tuning starts (11 to 14) of SmolLM2 gave .768 for the happiness question (.550, .822, .850 and .851). The other branches of the same starts gave .666 for the same judgment, .692 for the same rule, .570 for none, .548 for the other judgment and .573 for the other judgment*. We predicted a gain of at least .05 over none and an advantage over the food question* in at least three of four starts, and both held.

\paragraph{Changing the rule.}
The experiment of Section~\ref{sec:swap} starts from the settings of the SmolLM2 news run and changes four things. The learning rate in practice is $3\cdot10^{-4}$ for both rules, and $4\cdot10^{-4}$ for the food rule in the same starts (1101 to 1116). The happy question takes the place of the praise question, in acquisition as in practice. Routing reviews, test reviews and the two halves used for calibration are balanced over the four combinations of the judgments. Routing reviews in practice are reused once their pool is exhausted. We required the reversal to average at least .10, with a 99\% interval above zero and the same sign in at least 13 of 16 starts, and each other comparison to have a 95\% interval above zero. The reversal, the two halves of it at $3\cdot10^{-4}$, the gain of the happy question under the praise rule, and the two comparisons at $4\cdot10^{-4}$ all met their requirement. Tables~\ref{tab:swap} and~\ref{tab:swappairs} give all conditions and all three scores. All six comparisons also have intervals above zero under the swap test. Under four-way scoring the reversal remains (.159), as do the advantage of the happy question under the praise rule and that of the food question at $4\cdot10^{-4}$. The advantage of the food question at $3\cdot10^{-4}$ (.067) and the gains over no auxiliary task have intervals that include zero, and two mismatched questions fall below no auxiliary task.

\begin{table}[h]
\centering\footnotesize\setlength{\tabcolsep}{3.6pt}
\caption{Two rules, two questions, SmolLM2-360M, 16 starts. Late means. Before practice the rule score is .951 for the praise rule and .994 for the food rule. \emph{Happy} and \emph{Food} are accuracies on the two questions and \emph{Loss} is the training loss of the auxiliary task.}
\label{tab:swap}
\begin{tabular}{@{}llrrrrrrrr@{}}
\toprule
Rule, learning rate & Auxiliary task & Rule & Range & Swap & Four-way & Routing & Happy & Food & Loss\\
\midrule
\rowfile inputs/swap.tex
\bottomrule
\end{tabular}
\end{table}

\begin{table}[h]
\centering\footnotesize\setlength{\tabcolsep}{3.2pt}
\caption{Comparisons for Table~\ref{tab:swap}, with 95\% intervals and the number of starts, out of 16, with a positive difference. \emph{Reversal} is the advantage of the food question over the happy question under the food rule minus the same advantage under the praise rule. The learning rate is $3\cdot10^{-4}$ unless given.}
\label{tab:swappairs}
\begin{tabular}{@{}lrrrrrrrrr@{}}
\toprule
 & \multicolumn{3}{c}{Rule score} & \multicolumn{3}{c}{Swap} & \multicolumn{3}{c}{Four-way}\\
\cmidrule(lr){2-4}\cmidrule(lr){5-7}\cmidrule(l){8-10}
Comparison & Mean & 95\% interval & $+$ & Mean & 95\% interval & $+$ & Mean & 95\% interval & $+$\\
\midrule
\rowfile inputs/swappairs.tex
\bottomrule
\end{tabular}
\end{table}

The learning rates were chosen on starts 11 to 14. At $2\cdot10^{-4}$ the food rule barely wore (.849 without an auxiliary task) and the questions did not separate (.843 for food, .886 for happy), while the praise rule already favored the happy question (.747 against .568). At $3\cdot10^{-4}$ the reversal was .22, positive in all four starts. Two further questions were tried on these starts. The food question with 8\% flipped labels gave .736 at $2\cdot10^{-4}$ and .622 at $4\cdot10^{-4}$ under the food rule, below the unflipped question at both rates. Asking whether both halves of a review are by the same writer gave .512 under the praise rule at $2\cdot10^{-4}$. The models answered that question correctly about 70\% of the time.

\paragraph{Qwen3-4B.}
Starts 1, 2, 3, 4 and 11 had served for tuning in smaller models. After seeing none and the same judgment in start 1, and before running the other four starts, we predicted that the same judgment would exceed both other branches by at least .05 on average and in at least four of five starts. The differences were .116 over none and .127 over the other judgment*, positive in all five. Gradients were accumulated over groups of 12 prompts in starts 1 and 2 and of eight in the others. The first attempt at start 3 ran out of memory after step 2,000 of its second branch and was repeated in full. Up to that point it had given .503 for none and .589 for the same judgment, against .494 and .640 in the repetition. The weights moved by about 7\%, against 3\% in the 0.6B news run.

\section{The takeover experiments in full}
\label{app:v1}
This appendix reports the experiments behind Section~\ref{sec:takeover}. Intervals here are 95\% bootstrap intervals over starts.

\subsection{Task and training}
\subsubsection{Two solutions to the same orders}
Each item has a material $m$ and an origin $o$, independent and uniform in $\{0,1,2,3\}$, and one of eight uniform IDs $q$. A random map $b$ assigns two IDs to each of four boxes. A command consists of a rule $t$ and a keyboard $k$, each in $\{0,1,2,3\}$. The correct button and the shortcut button are
\[
 y_M=(m\oplus t)\oplus k,\qquad y_I=b(q)\oplus k,
\]
where $\oplus$ is bitwise exclusive OR. During \emph{acquisition}, $t$ and $k$ are independent and uniform. During \emph{practice} we sample the same items and keyboards and set $t=m\oplus b(q)$, which selects exactly the orders with $y_M=y_I$. The label is always $y_M$. Figure~\ref{fig:order} shows an example.

Material and origin must be read from continuous evidence. Each attribute has two bits and three readings. A bit is one when its reading has the same sign as the third, polarity reading. Polarity is a fresh fair sign and all magnitudes are independent draws from $[0.005,1.995]$, so the attribute is always determined but some items have very low contrast. ID is a one-hot vector of amplitude four.

The exact rule and the lookup are both perfect on practice orders. The trained networks begin practice with a small error on low-contrast items: they pack 97.4\% of orders correctly by material, and a lookup by ID reaches 100\%. The shortcut therefore offers a small gain in accuracy, whose role we examine in Section~\ref{sec:when}.

Each attribute also has six \emph{checks}, one per two-element subset of its values, which ask whether the attribute belongs to the subset, and one four-way \emph{report}. During practice a network can use material for every check and still pack entirely by ID.

\subsubsection{Model and branches}
The main model has four tokens. For each attribute we sum the three readings times distinct learned vectors and divide by $\sqrt3$. The third token embeds ID and the last is a learned query. Two pre-normalized causal Transformer blocks follow, each with three attention heads of width eight and a 64-unit GELU feed-forward layer. The final query state $h$ has width 24. A command selects four rows of a linear readout $W$ with their biases, giving 16 packing commands, 12 checks and two reports. The model has 14,840 parameters.

Each acquisition update uses 128 orders and, for each attribute, 64 checks and 32 reports. Acquisition ends once a network passes two consecutive evaluations, 100 updates apart: at least 95\% on packing, on a changed keyboard and on a changed rule, at least 90\% on every check, on every report and on following material in conflicts, and at most 35\% packing accuracy when attention between positions is blocked (chance is 25\%). Appendix~\ref{app:task} gives the remaining criteria.

We copy the weights and optimizer state into three branches. A and B see the same 128 auxiliary items and subsets, and all three branches receive the same 128 orders at every step. With $L$ denoting batch means, practice minimizes
\begin{equation}
 \tfrac12 L_{\pack}+\tfrac{\alpha}{2}L_{\mathrm{check}},
 \qquad \alpha_C=0 .
 \label{eq:loss}
\end{equation}
Training uses AdamW with learning rate .003, coefficients $(.9,.98)$, gradient clipping at unit norm, and weight decay .02 during acquisition and .1 during practice. We chose $\alpha=1/16$ in a calibration on B and C alone, as the largest of $\{1,1/4,1/16\}$ at which at least half of the networks in each switched, and also report $\alpha=1$.

\subsection{Measuring dependence and takeover}
\label{sec:measure}
\paragraph{Conflicts.}
Starting from an agreement order, choose a nonzero two-bit offset $d$ and change only $m$ to $m\oplus d$, or only $q$ to an ID with box $b(q)\oplus d$. Let $a$ be the original button and $a'=a\oplus d$. In the first case the rule selects $a'$ and ID selects $a$. In the second their roles reverse. We pool the two equally.

\paragraph{Relative material effect.}
Write $s(h;t,k)$ for the logit of $a'$ minus that of $a$. Take two donor states that differ only in material, $m$ versus $m\oplus d$, and share fresh sensory readings and an ID whose box is neither candidate. With the command fixed, define
\begin{equation}
 J_M = \ee[s(h_{\rm new};t,k)-s(h_{\rm old};t,k)],\qquad
 K = \ee[s(h;t,k\oplus d)-s(h;t,k)],\qquad R=J_M/K .
\end{equation}
$R$ expresses the effect of material in units of a keyboard change, so that a uniform growth of the logits leaves it unchanged. The matching effect $J_I$ changes only the donor's ID between the two candidate boxes. We also use the factorial input effects $D_M$ and $D_I$, which change one cue at both settings of the other. In this task they satisfy
\begin{equation}
 D_M+D_I=K
 \label{eq:sum}
\end{equation}
for any network (Appendix~\ref{app:identity}): a larger share for one cue is a smaller share for the other.

\paragraph{Outcomes.}
Every 100 updates from 0 to 4,800 we evaluate 1,536 held-out orders and their counterfactuals. For the first question we compare the time average $\bar R$ between A and B. For the second we count \emph{takeovers}. A takeover is confirmed at the second of two successive evaluations at which
\begin{itemize}
\item ordinary and changed-keyboard accuracy are at least 95\%, and ID decides more than half of the conflicts,
\item $J_M$ and $R$ are below their starting values,
\item $J_I$ exceeds both its starting value and $J_M$, and $D_I>D_M$.
\end{itemize}
Dropping everything except ordinary accuracy and the ID majority gives the same events in all 24 main starts.

\paragraph{Statistics.}
The unit of analysis is an independently trained start, with its own data stream and box map. We use 24 main starts, 12 starts with the two sensory fields reversed, and 16 follow-up starts in the original order. We report exact sign-flip tests for paired mean differences and exact binomial tests for discordant takeover pairs, Holm-corrected within each pair of tests, and 95\% bootstrap intervals over starts. The two outcomes above, and the recovery contrasts reported with $p$ values in Section~\ref{sec:access}, were specified before their data were inspected. All other analyses are exploratory.

\begin{figure}[t]
\centering\includegraphics[width=\linewidth]{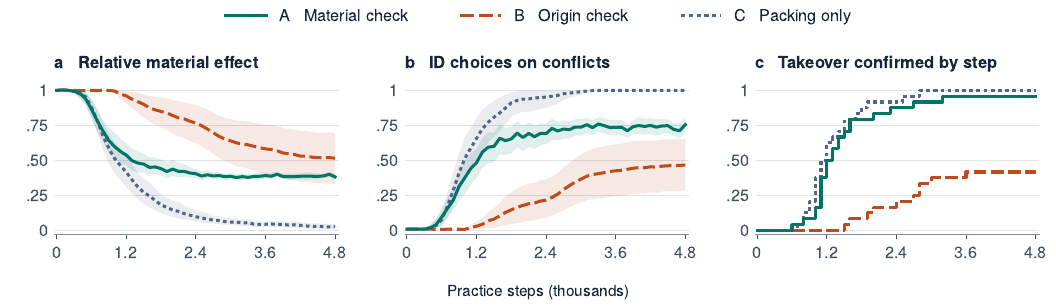}
\caption{Practice in the main cohort. (a, b) Means over 24 starts with pointwise 95\% bootstrap intervals. (c) Fraction of starts with a confirmed takeover. All branches receive the same packing orders at every step.}
\label{fig:course}
\end{figure}

\subsection{Which cue controls packing?}
\label{sec:control}
All 24 main starts qualified, after 575 updates on average. They packed 97.4\% of ordinary orders correctly and followed material on 97.4\% of conflicts.

\begin{table}[t]
\centering\small
\caption{Matched practice. $\bar R$ is the time-averaged relative material effect and ID the final share of conflicts decided by ID. \emph{Ever} counts takeovers by step 4,800 and \emph{Last} counts networks that meet the criterion at both final evaluations.}
\label{tab:main}
\begin{tabular}{@{}lrrrrr@{}}
\toprule
Branch & $\bar R$ & ID & Accuracy & Ever & Last\\
\midrule
\multicolumn{6}{@{}l}{\emph{Main cohort}, $n=24$, $\alpha=1/16$}\\
A\quad Material check & .511 & .755 & 1.000 & 23 & 21\\
B\quad Origin check & .760 & .467 & .995 & 10 & 10\\
C\quad Packing only & .276 & 1.000 & 1.000 & 24 & 24\\
\midrule
\multicolumn{6}{@{}l}{\emph{Same starts, equal weight}, $\alpha=1$}\\
A\quad Material check & .690 & .396 & .999 & 15 & 4\\
B\quad Origin check & .948 & .114 & .988 & 2 & 2\\
\midrule
\multicolumn{6}{@{}l}{\emph{Reversed fields}, $n=12$, $\alpha=1/16$}\\
A\quad Material check & .455 & .839 & 1.000 & 12 & 12\\
B\quad Origin check & .637 & .628 & .998 & 7 & 7\\
C\quad Packing only & .226 & 1.000 & 1.000 & 12 & 12\\
\midrule
\multicolumn{6}{@{}l}{\emph{Follow-up}, $n=16$, $\alpha=1/16$}\\
A\quad Material check & .516 & .744 & 1.000 & 16 & 15\\
B\quad Origin check & .660 & .574 & .997 & 8 & 8\\
C\quad Packing only & .259 & 1.000 & 1.000 & 16 & 16\\
\bottomrule
\end{tabular}
\end{table}

\paragraph{Dependence on material.}
Both checks kept packing more dependent on material than packing alone (Figure~\ref{fig:course}, Table~\ref{tab:main}). The material check raised $\bar R$ by .235 over C $[.209,.261]$. The origin check raised it further: $\bar R_A-\bar R_B=-.249$ $[-.346,-.150]$, $p=.00028$. The gap was $-.291$ at step 800, $-.362$ at step 2,400 and $-.133$ $[-.318,.054]$ at the end.

\paragraph{Takeover.}
ID took over in 23 of 24 A branches, 10 of 24 B branches and all 24 C branches. All 13 discordant A--B pairs switched only in A ($p=.00028$). Takeover was confirmed at step 1,567 on average in A, 3,813 in B and 1,308 in C, counting networks that never switched as 4,800. At the end of practice, networks in A still answered a changed keyboard with 100.0\% accuracy but a changed rule with only 23.6\%, as a lookup from ID would.

\paragraph{Competition rather than loss.}
The raw material effect $J_M$ was close in A and B (13.85 and 13.51 logits, difference $0.34$ $[-1.20,1.94]$). What differed was ID, whose effect was larger in A by 8.96 logits $[5.51,12.27]$. Networks in A held on to material and added a stronger competitor.

\paragraph{Further cohorts.}
The ordering recurred in both later cohorts. With reversed fields the difference in $\bar R$ was $-.182$ $[-.341,-.025]$ and the difference in takeover rate .417 $[.167,.667]$ (both $p=.115$, 12 starts). In the follow-up they were $-.144$ $[-.276,-.011]$ ($p=.058$) and .500 $[.250,.750]$ ($p=.016$, 16 starts).

\paragraph{Strength of the auxiliary task.}
With equal weight, takeovers fell to 15 of 24 in A and 2 of 24 in B, and only four A branches still met the criterion at the end. A strong enough auxiliary task can hold off the shortcut within this window, and the origin check again did so more often.

\subsection{What protects the origin branch?}
\label{sec:source}
Origin checks are harder at the start of practice (95.4\% correct, against 98.2\% for material), and their gradients are nearly orthogonal to those of packing (cosine .002, against .189 for material). They could slow the shortcut through the size of their gradients or through the way the optimizer handles them.

\paragraph{Gradient size.}
On 12 new starts we rescaled the auxiliary gradients on the shared trunk at every step, so that A and B had equal norms. A switched in 12 starts and B in six, with or without matching, and the gap in $\bar R$ changed by $-.005$ $[-.102,.088]$.

\paragraph{Gradient clipping.}
Clipping was active on 13\% of updates in A and 44\% in B, where it also shrinks the packing gradient. We tested its role in an independent reimplementation of the task, model and training loop, with 24 new starts. With clipping, it reproduced the main result: takeover in 24 A, 11 B and 24 C branches (Table~\ref{tab:clip}). Without clipping, B rose to 18. Seven starts switched only without clipping and none only with it ($p=.016$). A and C stayed at 24. Clipping therefore accounts for part of the protection. The six starts that still separated A from B all switched in A only ($p=.031$).

\begin{table}[t]
\centering\small
\caption{Independent reimplementation, 24 new starts. Networks branch either on meeting the acquisition criteria (621 updates on average) or after 6,000 updates. Entries are the number of starts with takeover. Accuracy is packing accuracy on agreement orders when practice begins.}
\label{tab:clip}
\begin{tabular}{@{}llrrrr@{}}
\toprule
Branch point & Clipping & Accuracy & A Material & B Origin & C Packing\\
\midrule
On criteria & Yes & .974 & 24 & 11 & 24\\
On criteria & No & .974 & 24 & 18 & 24\\
After 6,000 updates & Yes & .989 & 23 & 3 & 24\\
After 6,000 updates & No & .989 & 24 & 6 & 24\\
\bottomrule
\end{tabular}
\end{table}

\paragraph{Longer acquisition.}
The same 24 starts, trained for 6,000 updates before branching, gave a wider gap: takeover in 23 A, 3 B and 24 C branches with clipping, and in 24, 6 and 24 without. All 20 discordant A--B pairs switched only in A ($p<10^{-5}$). Longer acquisition protected B in eight starts and exposed none ($p=.008$), while A and C switched as before.

\subsection{What can the final network still do?}
\label{sec:access}
Two networks can press the same shortcut button for different reasons. One may retain evidence for material that loses to stronger evidence from ID. Another may give material little weight under any ID.

\subsubsection{Averaging over identifiers}
For each order we keep the sensory readings $x$ and the command fixed, evaluate all eight IDs, and choose the button with the highest mean logit,
\begin{equation}
 \hat y=\arg\max_j\ \frac18\sum_{q=0}^{7} f_T(x,q;t,k)_j ,
 \label{eq:avg}
\end{equation}
where $f_T$ is the final network. This form of feature marginalization \citep{zintgraf} needs the list of IDs. A pure lookup falls to chance under it, and a pure material solution is unchanged.

\begin{figure}[t]
\centering\includegraphics[width=\linewidth]{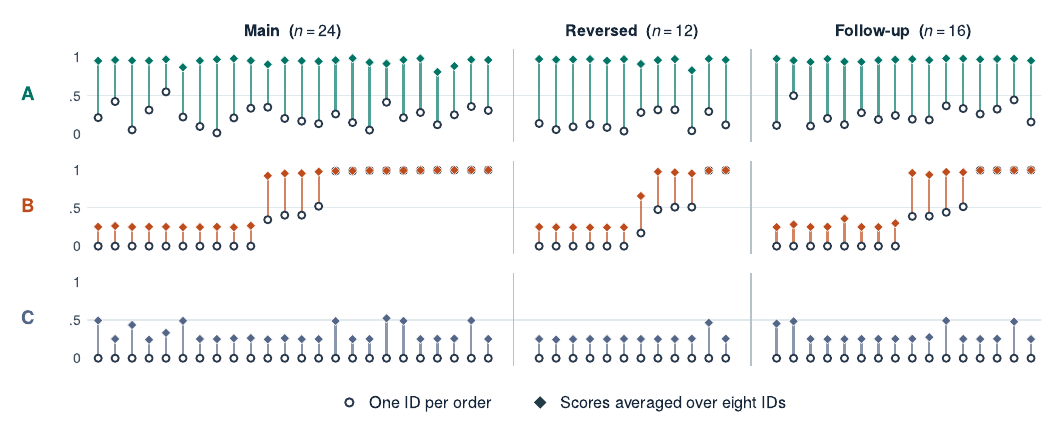}
\caption{Rule following on conflicts at the end of practice. Each column is one start, shared across the three rows and ordered within a cohort by B's rate. Circles show the rate under the presented ID, diamonds the rate after averaging scores over IDs with the weights fixed.}
\label{fig:forks}
\end{figure}

In the 16 follow-up starts, averaging raised rule following in A from 25.2\% to 96.9\%, a gain of .717 $[.662,.768]$. C reached 30.9\%, which puts A ahead by .660 $[.611,.702]$. Both contrasts were positive in every start ($p=.000061$ each). B reached 62.4\%. Averaging over origin instead left A at 25.1\%, and averaging over material took it to 0.0\%. In the main and reversed cohorts A reached 94.8\% and 95.7\%.

\paragraph{Both behaviors in one network.}
In 12 of the 16 follow-up starts, the same A network let ID decide most conflicts and followed material at least 95\% of the time after averaging. The counts were 16 of 24 and 10 of 12 in the earlier cohorts, and zero for B and C in every cohort. Figure~\ref{fig:forks} shows why. Networks in A sit between the two cues, and averaging recovers the rule even after takeover. In B, recovery follows the outcome. Across the three cohorts, 27 B networks avoided takeover, and every one of them followed material on at least 92\% of conflicts after averaging. Of the 25 that were taken over, 24 fell to between 24\% and 36\%, where chance is 25\%, and one reached 65\%. The reimplementation showed the same split. With an unrelated auxiliary task, losing control nearly always meant losing the rule. With one that used the judgment, it did not.

\subsubsection{Restoring the earlier classifier}
The branches share an acquisition checkpoint, so its packing readout $W_0$ can be applied to the final state $h_T$. In the main cohort this raised rule following in A from 23.8\% to 97.5\%, with ordinary accuracy above 98\%. The same operation gave 64.5\% in B and 25.2\% in C, with ordinary accuracy of 71.6\% and 39.2\%. In the reversed cohort A rose from 16.0\% to 97.6\%, a gain of .816 $[.757,.871]$, and exceeded C by .758 $[.731,.784]$, in every start ($p=.00098$ each).

C might have kept the rule in rotated coordinates. We fitted label-free maps from final to acquisition states on matching items, as in model stitching \citep{stitch}. Centering, orthogonal alignment and rescaling gave 97.7\% in A and 26.3\% in C. A ridge map gave 98.6\% and 35.4\%.

\subsection{How the two cues reach the decision}
\label{sec:inside}
The interventions below use the main and reversed cohorts, with 1,536 orders for localization and 3,072 separate orders for evaluation.

\paragraph{Reports, checks and actions come apart.}
We replace the material coordinates of a state, defined by the span of the four centered class means, with those of a donor. We then ask the \emph{same edited state} for a material report, a material check and a packing decision. In A at the end of practice, the report and the check both changed correctly on 95.9\% of trials. Requiring packing to change as well reduced the rate to 23.2\%, down from 93.9\% at acquisition. An origin edit changed the material check on 0.14\% of trials. The network can report and use a judgment that rarely decides its action.

\paragraph{A three-dimensional edit suffices.}
We next restored the old readout only along the directions that separate the four ID boxes,
\begin{equation}
 W_{\rm edit}(h)=W_T(h)-(V_T-V_0)P(h-\mu),
\end{equation}
where $V_0,V_T$ are the linear parts of the old and final readouts, $P$ projects onto the ID box directions and $\mu$ is the mean state. This rank-three edit gave 95.9\% rule following in A with 97.3\% ordinary accuracy. Edits of the same rank along material, origin and random directions gave 10.6\%, 36.6\% and 30.0\%. The ID edit reduced the ID effect from 22.87 to 0.55 logits and left the material effect at 13.86, from 14.00. It transfers across identifiers: fitted on one ID per box and tested on the other four, it gave 95.6\%.

\begin{figure}[t]
\centering
\includegraphics[width=.62\linewidth]{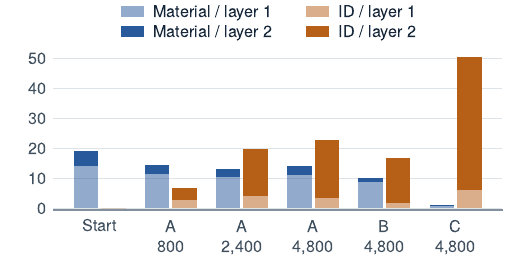}
\caption{How a change of material (left bar of each pair) or of ID (right bar) reaches the query. Light segments enter through the first layer, dark segments through the second. Segments sum to the full effect.}
\label{fig:paths}
\end{figure}

\paragraph{Material arrives early and ID late.}
The query starts without item information, so everything it learns about an item enters through one of the three first-layer heads or the three second-layer heads. We patch these six channels \citep{acdc} in all $2^6$ combinations and divide the effect between the layers by its Shapley value \citep{shapley}. At the end of practice in A, 11.19 of the 14.00 material logits entered through the first layer and 19.22 of the 22.87 ID logits through the second (Figure~\ref{fig:paths}). Reversed fields gave a similar split (11.88 of 13.45, and 23.22 of 23.94).

\paragraph{The readout helps the shortcut in.}
On 12 new starts we held the packing readout at its acquisition values while the rest of the network trained. Takeovers fell from 11 to 0 in A, from 4 to 0 in B and from 11 to 1 in C, and $\bar R$ rose from .548 to .801 in A and from .328 to .754 in C.

\subsection{When does takeover occur?}
\label{sec:when}
\paragraph{A predictive ID is needed.}
When the rule $t$ was sampled independently of ID during practice, neither A nor B switched in 12 starts, and $\bar R$ stayed at .996 and .997.

\paragraph{Starting accuracy.}
Practice begins with some packing errors, which a lookup would remove. We varied this margin through the length of acquisition. In the reimplementation, networks branched after 6,000 updates began practice at 98.9\% accuracy, up from 97.4\%. Takeover in C came later, at step 2,112 on average instead of 1,250, and still occurred in all 24 starts, including five that began above 99.3\%.

\begin{table}[t]
\centering\small
\caption{Other architectures. Entries give $\bar R$ and, in parentheses, the number of starts with takeover. The first four rows share eight data seeds and 4,800 steps. Pythia uses three starts and 2,400 steps.}
\label{tab:variants}
\begin{tabular}{@{}lrrrr@{}}
\toprule
Model & Starts & A Material & B Origin & C Packing\\
\midrule
Grouped readings (main) & 8 & .487 (8) & .642 (5) & .253 (8)\\
Separate readings & 8 & 1.000 (0) & 1.000 (0) & .999 (0)\\
Command in the query & 8 & .753 (3) & .691 (3) & .716 (4)\\
Feed-forward network & 8 & .545 (8) & .372 (8) & .273 (8)\\
Adapted Pythia-14M & 3 & .350 (3) & .180 (3) & .182 (3)\\
\bottomrule
\end{tabular}
\end{table}

\paragraph{Input format and architecture.}
Table~\ref{tab:variants} repeats the experiment in other models. Giving each of the six readings its own token, with the same number of parameters, removed takeover in every branch. These networks can represent the lookup: trained directly on ID labels, they chose the ID button on 100\% of conflicts. Placing the command in the query produced takeover in about half the starts and no gap between A and B. In a feed-forward network every branch switched, and the sign of $R_A-R_B$ reversed during practice, from $-.293$ at step 800 to $+.256$ at step 2,400. Pythia-14M \citep{pythia}, with our inputs and readout in place of its embeddings and language head, switched in all nine branches. The advantage of the unrelated task thus depends on how evidence is grouped and on where the command enters.

\section{Task and training details}
\label{app:task}
\paragraph{Population.}
The box map $b$ is uniform over assignments of eight IDs to four boxes with two IDs per box. Material, origin, ID and keyboard are independent and uniform. During acquisition the rule $t$ is also uniform and independent. The practice distribution is the acquisition distribution conditioned on $m\oplus t=b(q)$. This event has probability $1/4$ for every $(m,o,q,k)$, so conditioning leaves the distribution of $(m,o,q,k)$ unchanged and sets $t=m\oplus b(q)$. ID alone therefore predicts neither the material nor the button.

\paragraph{Sensory readings.}
An attribute value has bits $(d_1,d_2)$. With a fair polarity $\sigma\in\{-1,1\}$ and independent $u_i\sim\mathrm{Uniform}(.005,1.995)$, its readings are
\[
 \bigl(\sigma(2d_1-1)u_1,\ \sigma(2d_2-1)u_2,\ \sigma u_3\bigr).
\]
An input has 14 entries: six readings and the scaled one-hot ID.

\paragraph{Auxiliary items.}
Auxiliary items are drawn independently, with no relation between ID and attributes. A and B use the same items and the same subsets, and differ only in which attribute is queried.

\paragraph{Acquisition criteria.}
In addition to the accuracies in the main text, exchanging material in the state must move both packing and the material report toward the new value on at least 20\% more trials, and $J_M$ must exceed the mean absolute effect of an origin change. Acquisition is limited to 6,000 updates.

\paragraph{Directed effects.}
The donor pair for $J_M$ uses an ID with box $b(q)\oplus e$, where $e=2$ if $d=1$ and $e=1$ otherwise, so that its box is neither candidate. The pair for $J_I$ uses, for each candidate box, the ID that does not appear in the conflict orders. Both donors in a pair share polarities and magnitudes. The input effects are
\[
 D_M=\tfrac12\ee[s_{10}-s_{00}+s_{11}-s_{01}],\qquad
 D_I=\tfrac12\ee[s_{01}-s_{00}+s_{11}-s_{10}],
\]
where $s_{ij}$ is the logit contrast after changing material ($i=1$) or ID box ($j=1$).

\paragraph{Implementation.}
Training used PyTorch 2.6.0 on an RTX 3090, with BF16 autocasting and fused AdamW ($\epsilon=10^{-8}$), and no dropout.

\section{Why the two input effects sum to the keyboard effect}
\label{app:identity}
Fix $d$. Replacing $(m,b)$ by $(m\oplus d,b\oplus d)$ preserves $t$ and the distribution of agreement orders and exchanges $a$ and $a'$, so $\ee s_{11}=-\ee s_{00}$. The same substitution gives $\ee s_{10}=-\ee s_{01}$. Replacing $k$ by $k\oplus d$ also exchanges the two buttons, so $K=-2\ee s_{00}$. Adding the definitions of $D_M$ and $D_I$ cancels the conflict terms,
\[
 D_M+D_I=\ee[s_{11}-s_{00}]=-2\ee s_{00}=K,
\]
which is Eq.~\eqref{eq:sum}. The two IDs of a box have the same distribution, so $J_I=D_I$ in expectation. $J_M$ is measured at a third box and can differ from $D_M$. In the main cohort the A--B difference in the time average of $D_M/K$ was $-.250$, against $-.249$ for $R$.

\section{Cohorts and tests}
\label{app:cohorts}
\begin{center}\footnotesize
\begin{tabularx}{\linewidth}{@{}lrX@{}}
\toprule
Cohort & Starts & Use\\
\midrule
Calibration & 4 & Choice of $\alpha$ on B and C\\
Main & 24 & Both primary outcomes, $\alpha=1/16$ and $\alpha=1$. The first 12 also give the branches without a predictive ID\\
Reversed fields & 12 & Repetition with origin first, and tests of the restored classifier\\
Follow-up & 16 & Repetition in the original order, and tests of averaging over IDs\\
Fixed readout & 12 & Practice with and without a trainable packing readout\\
Gradient matching & 12 & Practice with and without equal auxiliary gradient norms\\
Architectures & 8 & Four models on shared data streams\\
Adapted Pythia & 3 & Pretrained backbone\\
Reimplementation & 24 & Gradient clipping and longer acquisition\\
\bottomrule
\end{tabularx}
\end{center}
The path analysis was specified while the main cohort was training. The restored-classifier tests were specified after nine main starts and applied to the reversed cohort. Averaging over IDs was specified after the main study and tested on the follow-up cohort. Earlier versions of the task that replaced the sensory readings by table lookup did not produce sustained takeover in Transformers.

\apptable{\begin{tabular}{@{}llrrrrr@{}}\toprule
Cohort & Contrast & Estimate & 95\% interval & $+/-$ & $p$ & Adjusted $p$\\
\midrule
Main & $\bar R$, A $-$ B & $-.249$ & $[-.346,-.150]$ & 6/18 & .00014 & .00028\\
Main & Takeover, B $-$ A & $-.542$ & $[-.750,-.333]$ & 0/13 & .00024 & .00028\\
\midrule
Reversed & $\bar R$, A $-$ B & $-.182$ & $[-.341,-.025]$ & 4/8 & .058 & .115\\
Reversed & Takeover, B $-$ A & $-.417$ & $[-.667,-.167]$ & 0/5 & .063 & .115\\
\midrule
Reversed & Old $-$ final readout, A & $.816$ & $[.757,.871]$ & 12/0 & .00049 & .00098\\
Reversed & Old readout, A $-$ C & $.758$ & $[.731,.784]$ & 12/0 & .00049 & .00098\\
\midrule
Follow-up & $\bar R$, A $-$ B & $-.144$ & $[-.276,-.011]$ & 5/11 & .058 & .058\\
Follow-up & Takeover, B $-$ A & $-.500$ & $[-.750,-.250]$ & 0/8 & .0078 & .016\\
\midrule
Follow-up & Averaged $-$ native, A & $.717$ & $[.662,.768]$ & 16/0 & .00003 & .00006\\
Follow-up & Averaged, A $-$ C & $.660$ & $[.611,.702]$ & 16/0 & .00003 & .00006\\
\bottomrule\end{tabular}}
For paired differences we enumerate all sign assignments. For takeover we apply the two-sided binomial test to discordant pairs. Holm adjustment is applied within each pair of rows. Intervals resample starts 50,000 times.

\section{Trajectories}
\label{app:traj}
\apptable{\setlength{\tabcolsep}{3.5pt}\begin{tabular}{@{}llrrcrrrrrrr@{}}\toprule
Cohort & Branch & $n$ & Ever & Exact 95\% & Last & Strict & $>.60$ & $>.75$ & Three & Five & Time\\
\midrule\rowfile inputs/risk.tex \bottomrule\end{tabular}}
\emph{Ever} counts confirmed takeovers, with an exact binomial interval for the rate. \emph{Last} requires the criterion at both final evaluations. \emph{Strict} also requires 95\% ordinary accuracy at every evaluation. The next two columns raise the threshold on ID choices from .50. \emph{Three} requires three consecutive evaluations and \emph{Five} the last five. \emph{Time} averages the confirmation step, with 4,800 for starts that never switched. \emph{Equal} denotes $\alpha=1$.

\begin{figure}[h]
\centering\includegraphics[width=\linewidth]{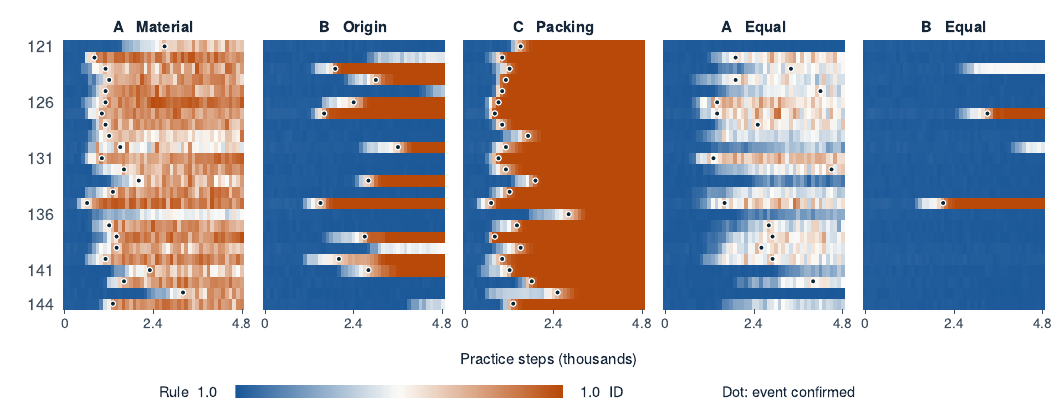}
\caption{Every main start. Rows are the same starts in all panels. Color is the fraction of conflicts decided by ID minus the fraction decided by the rule. Dots mark confirmed takeovers.}
\end{figure}

\apptable{\setlength{\tabcolsep}{3.6pt}\begin{tabular}{@{}llrrrrrrrrrr@{}}\toprule
Cohort & Branch & $\bar J_M$ & $\bar J_I$ & $\bar K$ & Rule & ID & $R_{800}$ & $R_{2400}$ & $R_{4800}$ & Rule$'$ & Key$'$\\
\midrule\rowfile inputs/times.tex \bottomrule\end{tabular}}
The first five columns are time averages, and \emph{Rule} and \emph{ID} are shares of conflicts. \emph{Rule$'$} and \emph{Key$'$} are final accuracies after changing only the rule or only the keyboard.

\begin{figure}[h]
\centering\includegraphics[width=\linewidth]{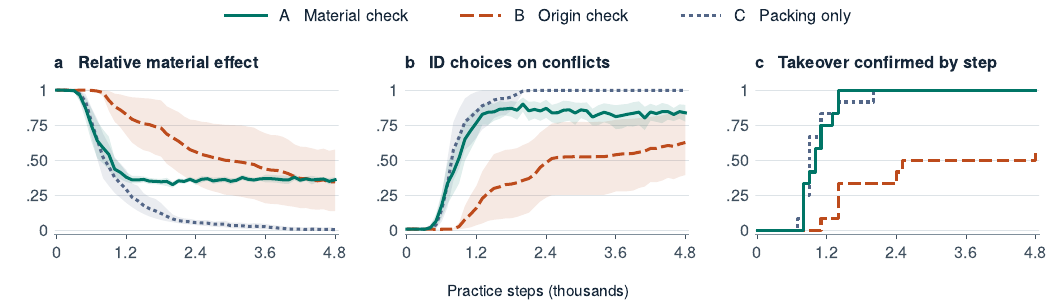}
\caption{Practice in the 12 starts with reversed sensory fields, plotted as in Figure~\ref{fig:course}.}
\end{figure}

\section{Internal interventions}
\label{app:inside}
We enumerate all combinations of $(m,o,q,k,d)$ with $t=m\oplus b(q)$ and draw fresh readings for each panel. A cue's subspace is the span of its four centered class means at the site and checkpoint in question. The ridge decoder has penalty $.001$ times the mean diagonal of the feature covariance.

\apptable{\setlength{\tabcolsep}{3.4pt}\begin{tabular}{@{}llrrrrrrrrrr@{}}\toprule
Cohort & Branch & Step & Dec M & Dec I & Report & Check & Switch & Local & Initial & Rand & Origin\\
\midrule\rowfile inputs/patch.tex \bottomrule\end{tabular}}
\emph{Dec M} and \emph{Dec I} are decoding accuracies for material and ID box from the final query. \emph{Report} and \emph{Check} are the network's own accuracies on material. \emph{Switch} is the share of trials on which exchanging the material coordinates changes packing to the new target. \emph{Local}, \emph{Initial} and \emph{Rand} are the resulting logit changes with the current, acquisition and random subspaces. \emph{Origin} is the mean absolute change after an origin edit.

\paragraph{Attribution to six channels.}
Let $N$ index the three first-layer heads and the three second-layer heads, and let $v(S)$ be the mean logit contrast when the channels in $S$ carry donor values. A first-layer channel is the head's output at the query. A second-layer channel is the head's keys and values at the prefix. With $E$ the first-layer and $L$ the second-layer channels, the first layer contributes
\[
 \tfrac12\{v(E)-v(\varnothing)+v(E\cup L)-v(L)\},
\]
and the second layer contributes the rest. The contribution of a single channel $j$ is
\[
 \phi_j=\sum_{S\subseteq N\setminus\{j\}}\frac{v(S\cup\{j\})-v(S)}{6\binom{5}{|S|}} .
\]

\apptable{\setlength{\tabcolsep}{3.6pt}\begin{tabular}{@{}llrrrrrrrrr@{}}\toprule
Cohort & Branch & Step & M early & M late & M int. & ID early & ID late & ID int. & Top M & Top ID\\
\midrule\rowfile inputs/paths.tex \bottomrule\end{tabular}}
\emph{Early} and \emph{late} are the two layers and \emph{int.}\ is their interaction. \emph{Top} is the mean of $\max_j|\phi_j|/\sum_j|\phi_j|$: in A at step 4,800, one head carried 83\% of the ID effect and 42\% of the material effect.

\section{Averaging and restored readouts}
\label{app:readout}
\apptable{\begin{tabular}{@{}llrrrrrrr@{}}\toprule
Cohort & Branch & Starts & ID majority & Both & Native ID & Rule & Accuracy & Key\\
\midrule\rowfile inputs/neutral.tex \bottomrule\end{tabular}}
\emph{ID majority} counts networks that let ID decide more than half of the conflicts at the final checkpoint. \emph{Both} also requires at least 95\% rule following after averaging. The last three columns are measured after averaging.

\apptable{\setlength{\tabcolsep}{3.8pt}\begin{tabular}{@{}llrrrrrrrrr@{}}\toprule
Cohort & Branch & Native & Old & Ortho & Scaled & Ridge & ID & Origin & Material & Prob.\\
\midrule\rowfile inputs/align.tex \bottomrule\end{tabular}}
Rule following on conflicts. \emph{Old} applies the acquisition readout to the final state. \emph{Ortho}, \emph{Scaled} and \emph{Ridge} first map the final states to acquisition coordinates. For centered late and early states $X,Y$ with $X^\top Y=U\Sigma V^\top$, the orthogonal map is $Q=UV^\top$, the scaled map multiplies it by $\mathrm{tr}(\Sigma)/\|X\|_F^2$, and the ridge map has penalty $.001\,\mathrm{tr}(X^\top X)/24$. The last four columns keep the final network and average logits over IDs, origins or materials, or probabilities over IDs.

\apptable{\begin{tabular}{@{}llrrrrrrr@{}}\toprule
Cohort & Branch & End & Old & Accuracy & Key & Fresh & Rev.\ acc. & Rev.\ rule\\
\midrule\rowfile inputs/grafts.tex \bottomrule\end{tabular}}
\emph{End} and \emph{Old} are rule following with the final and the acquisition readout. \emph{Accuracy} and \emph{Key} evaluate the old readout on ordinary and changed-keyboard orders, and \emph{Fresh} repeats \emph{Old} on a new panel. The last two columns apply the final readout to acquisition states. \emph{New free} denotes the trainable-readout branches of the fixed-readout cohort.

\begin{figure}[h]
\centering\includegraphics[width=\linewidth]{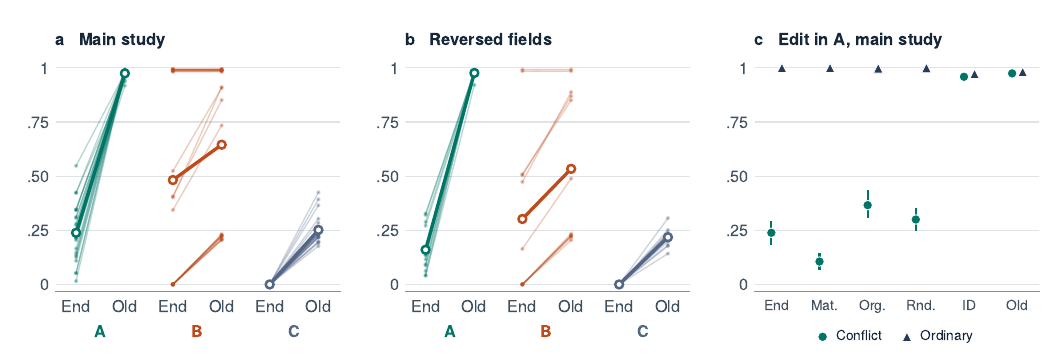}
\caption{Restoring the acquisition readout. (a, b) Rule following per start with the final and the old readout. Heavy lines join means. (c) Rank-three edits in A, with 95\% intervals over starts.}
\end{figure}

\apptable{\begin{tabular}{@{}llrrrrrrr@{}}\toprule
Cohort & Edit & Rule & Accuracy & Key & All three & Two & Material & ID\\
\midrule\rowfile inputs/edits.tex \bottomrule\end{tabular}}
Edits of the readout in A. \emph{Two} requires the report and the check to respond correctly to a common material edit, and \emph{All three} also requires packing to respond. The last two columns are effects in logits. \emph{Random} averages eight subspaces.

\apptable{\begin{tabular}{@{}llrrrrrrr@{}}\toprule
Cohort & Branch & Native & ID & Material & Origin & Random & Accuracy & Key\\
\midrule\rowfile inputs/holdout.tex \bottomrule\end{tabular}}
Rank-three edits fitted on one ID per box and evaluated on the other four IDs, averaged over the 16 splits. The first five columns are rule following. \emph{Accuracy} and \emph{Key} refer to the ID edit.

\section{Other architectures}
\label{app:arch}
\apptable{\setlength{\tabcolsep}{3.8pt}\begin{tabular}{@{}lrrrrrrrrrr@{}}\toprule
Model & $n$ & Updates & Pack & Rule & Check M & Check O & Isolated & End A & End B & End C\\
\midrule\rowfile inputs/variants.tex \bottomrule\end{tabular}}
\emph{Updates} is the mean length of acquisition. The next five columns describe the branch point, with \emph{Isolated} the packing accuracy when attention between positions is blocked. The last three are final accuracies.

The grouped and separate-reading Transformers have 14,840 parameters. The command-query model (12,660 parameters) adds a command embedding to the query token and uses one shared readout. The feed-forward network (5,520 parameters) has layers of width 14, 64 and 24 with GELU and the conditional readout of the main model. The adapted Pythia-14M keeps the six pretrained layers, tuned at learning rate .0003, and learns new input vectors and 30 conditional classifiers at .003.

To confirm that the lookup is learnable, we trained packing alone with the ID button as the target on orders where rule and ID can disagree. Two grouped and two separate-reading networks reached 100\% ID choices on conflicts, and two command-query networks 99.7\% and 100\%.

\section{Gradients and the reimplementation}
\label{app:grad}
\paragraph{Matching gradient norms.}
Let $g_A,g_B$ be the auxiliary gradients on the shared trunk and $n_A,n_B$ their norms. The matched condition replaces $g_j$ by $g_j\sqrt{n_An_B}/n_j$ at every step, before loss weighting, clipping and AdamW.

\apptable{\begin{tabular}{@{}llrrrrrr@{}}\toprule
Setting & Branch & Raw norm & Applied norm & Packing norm & Cosine & Clipped & Check loss\\
\midrule
Natural & A & 1.844 & 1.844 & .580 & .189 & .131 & .039\\
Natural & B & 1.686 & 1.686 & 1.918 & .002 & .436 & .086\\
Matched & A & 1.971 & 1.710 & .590 & .183 & .132 & .040\\
Matched & B & 1.736 & 1.710 & 1.988 & .002 & .451 & .085\\
\bottomrule\end{tabular}}
Averages over steps and 12 starts. \emph{Clipped} is the share of updates with total norm above one.

\paragraph{Reimplementation.}
We wrote the task generator, model, training loop and evaluation again from the description in Appendix~\ref{app:v1} and ran them on a CPU in 32-bit precision, with new random streams for initialization, training and evaluation. The architecture, loss, optimizer and schedule are those of the main model. Acquisition uses the accuracy criteria of the main text, without the changed-keyboard, blocked-attention and state-exchange criteria. Takeover is confirmed at the second of two successive evaluations with ordinary accuracy of at least 95\% and ID deciding more than half of the conflicts, the reduced criterion that reproduces every event in the main cohort. Each evaluation uses 2,048 agreement orders and 2,048 orders with independent rules, of which those with $m\oplus t\neq b(q)$ serve as conflicts, and the final evaluation uses 8,192 of each. The condition without clipping omits the clipping step during practice and changes nothing else. After practice with clipping, averaging over IDs gave rule following of 96.1\% in A, 64.8\% in B and 28.3\% in C. The 13 B networks that avoided takeover reached at least 90\%. Of the 11 that were taken over, ten reached at most 28\% and one 45\%.

\end{document}